\documentclass{article}

\usepackage[eandd,preprint]{neurips_2026}

\usepackage[utf8]{inputenc}
\usepackage[T1]{fontenc}
\usepackage[draft]{hyperref}
\usepackage{url}
\usepackage{booktabs}
\usepackage{amsfonts}
\usepackage{nicefrac}
\usepackage{microtype}
\usepackage{xcolor}
\usepackage{graphicx}
\usepackage{subcaption}
\usepackage{placeins}
\usepackage{float}
\usepackage{multirow}
\usepackage{amsmath}
\usepackage{amssymb}
\usepackage{pifont}
\usepackage{rotating}
\usepackage{makecell}
\usepackage{afterpage}
\newcommand{\yes}{\textcolor{green!50!black}{\ding{51}}}
\newcommand{\no}{\textcolor{red!60!black}{\ding{55}}}

\newcommand{\todo}[1]{\textcolor{red}{[TODO: #1]}}
\newcommand{\pending}[1]{\textcolor{blue}{[PENDING: #1]}}

\newcommand{\nPixels}{17{,}671}

\newcommand{\nRareSpecies}{12}

\newcommand{\GsvLoraMacroApAllOneNine}{0.442}

\newcommand{\GsvLoraMacroApTopFive}{0.746}

\newcommand{\GsvResnetFiveZeroMacroApAllOneNine}{0.287}

\newcommand{\LsinrMacroApAllOneNine}{0.123}

\newcommand{\LateSTwoPlusSOnePlusPSPlusSINRMacroApAllOneNine}{0.176}

\newcommand{\LateSTwoPlusSOnePlusPSPlusSINRMacroApTopFive}{0.399}

\newcommand{\LateSTwoPlusSOnePlusPSPlusSINRTopOneAccAll}{0.435}

\newcommand{\FewshotGsvLoraKOne}{0.126}

\newcommand{\FewshotGsvLoraKOneZeroZero}{0.267}

\newcommand{\FewshotGsvLoraKOneZeroZeroZero}{0.426}

\newcommand{\SupersampGsvKTwoFiveEnrichment}{37.5}
\newcommand{\SupersampGsvKTwoFivePerHundred}{230}

\newcommand{\SupersampTwostageKTwoFivePerHundred}{274}

\newcommand{\SupersampStwolocKTwoFivePerHundred}{882}

\newcommand{\supersampRandomPerHundred}{8{,}216}
\newcommand{\labelTopOneZeroShotPct}{25}
\newcommand{\labelTopOneCrossfitPct}{62}

\title{Agroforestree: A Multimodal Dataset for Individual Tree Detection and Species Identification}

\author{%
  \textbf{Siddharth Sachdeva \quad Sidharth Tadeparti \quad Hugo Ingelsson \quad Isabel Lopez}\\
  \textbf{Aaditya Nalawade \quad Aadesh Salecha \quad Chandrashekhar Biradar \quad David B Lobell}
}

\begin{document}

\maketitle

\begin{abstract}
Accurate tree species maps are needed for measuring and advancing carbon,
biodiversity, and food-security outcomes in agroforestry, but labeled
species data do not exist at scale. Data are particularly sparse in tropical
countries, such as India, which have the greatest potential for agroforestry
expansion. We develop a framework to scale groundtruth data to build
tree species maps using a cross-view geo-localization pipeline called NUTMGS.
This pipeline identifies trees in high-resolution satellite imagery and links detected
georeferenced tree bounding boxes to street-view images using GPS metadata
and ray tracing, linking each individual tree across five co-registered sensor
modalities. Applying NUTMGS yields \textbf{Agroforestree}, a training and
evaluation dataset spanning three tasks --- individual tree detection from
satellite, species identification from street-view imagery, and species
identification from remote sensing --- which together provide a framework for scaling data
to map individual tree species using globally available data. To our knowledge, \textbf{Agroforestree}
is the first expert-labeled individual-tree dataset to align each tree across
five co-registered sensor modalities. It contains \textbf{353,644
expert-labeled tree crowns} across 20 Indian states and \textbf{23,156 expert
species-labeled trees} in Rajasthan and Karnataka. We report species identification
for each modality and find that tree species classification using street-view imagery
achieves high accuracy across species, and that multi-spectral medium-resolution
remote sensing pixel timeseries yield more accurate species classification than
high-resolution satellite imagery. We evaluated various foundation models on our three tasks
including BIOCLIP, DINOv3, and AlphaEarth and find that only BIOCLIP-2 substantially improves accuracy
over supervised baselines.
\end{abstract}

\section{Introduction}
\label{sec:intro}

Agroforestry --- trees grown with crops or livestock in the same
landscape --- covers at least one billion hectares
globally~\citep{zomer2016globalagroforestry}, occurs predominantly in
developing-country smallholder systems, and represents over 5\,Gt
CO$_2$/yr in mitigation
potential~\citep{roe2019land,cardinael2021climate} alongside benefits
for food security and
biodiversity~\citep{nair2012agroforestry}. Unlike soil carbon and
other nature-based solutions, tree carbon accumulation is directly
measurable via satellite remote sensing, but only if tree species are known, as species-specific wood density varies
tenfold and determines carbon
storage~\citep{chave2009towards}. Knowledge of species composition would also assist many other goals, including supply chain development and assessments of nutrition outcomes. Crop type maps have
transformed field-crop monitoring at national and global
scales~\citep{begue2018remote,laguartasoler2024combining}, but
existing maps, and ground-based benchmarks such as
CropHarvest~\citep{tseng2021cropharvest}, exist mainly for annual crops grown in monocultures. In polycultures such as agroforestry, where
trees and crops grow in the same field, no large-scale labeled dataset or scalable labeling pipeline for individual-tree species identification exists.

\begin{figure}[H]
  \centering
  \includegraphics[width=0.55\linewidth]{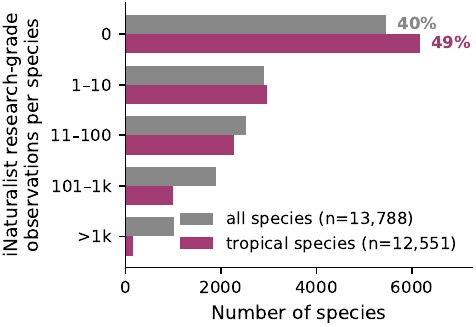}
  \caption{\textbf{iNaturalist coverage of useful native tree species.}
  Research-grade iNaturalist observations (via GBIF, April 2026) per
  GlobUNT~\citep{kindt2023globunt} species, for all species (global
  observations) and for species in tropical and subtropical families
  (tropical observations). 40\% of all species and 49\% of tropical
  species have zero observations.}
  \label{fig:inat_coverage}
\end{figure}

The primary public source of species observations for ML is
iNaturalist, but its coverage of useful native trees is sparse in key
agroforestry regions. Intersecting iNaturalist's research-grade
observations (via GBIF, April 2026) with GlobUNT~\citep{kindt2023globunt}
(Figure~\ref{fig:inat_coverage}) shows that \textbf{40\% of useful native tree species have zero
research-grade iNaturalist observations globally} and 79\% have fewer
than 100. The tropical gap is sharper: among ${\sim}$12,500 GlobUNT
species in tropical and subtropical families, 49\% have zero tropical
iNaturalist observations and 91\% have fewer than 100. Foundation models
pretrained on iNaturalist inherit this gap. Existing alternatives do not
scale to rural agroforestry: field inventories cost roughly \$50--\$100
per tree~\citep{fassnacht2016review}, while municipal-inventory scraping
requires city tree censuses and lost official Google access in May
2025~\citep{beery2022auto,autoarborist_turndown}. Agroforestree fills
this gap with scalable per-tree species data for useful native trees
underrepresented in public ML resources.

\begin{table}[b!]
  \centering
  \small
  \caption{Public tree benchmarks compared on label granularity, scale,
  modality count, extensibility, and label source.
  $N_{\text{det}}$: individual-tree detection labels.
  $N_{\text{spec}}$: species labels (at the granularity shown in
  ``Label unit''). ``---'' = not provided. $n_{\text{mod}}$:
  modalities linked per labeled unit. \textbf{Extensible?}: whether the
  labeling method can produce new labels for new species in new regions
  without requiring precursor data (municipal inventories, forest
  management records, plantation databases) that does not exist in
  rural agroforestry landscapes, where most of the world's smallholder
  tree cover occurs. Among species benchmarks, Agroforestree is the
  only one whose labeling method is extensible to such regions, and it
  has the highest modality count of any public tree benchmark
  (5, vs.\ 3 maximum in prior species benchmarks and 2 in
  Auto-Arborist).}
  \label{tab:comparison}
  \resizebox{\linewidth}{!}{
  \begin{tabular}{lllrrccl}
    \toprule
    Dataset & Label unit & Det.\ / Species & $N_{\text{det}}$ & $N_{\text{spec}}$ & $n_{\text{mod}}$ & Extensible? & Label source \\
    \midrule
    \multicolumn{8}{l}{\textit{Individual-tree detection benchmarks}} \\
    \midrule
    NEON~\citep{weinstein2019individual}        & Individual & Det.          & 31k     & ---      & 1 & \yes & Manual annotation            \\
    ReforesTree~\citep{reiersen2022reforestree} & Individual & Det.          & 4.6k    & ---      & 1 & \yes & Manual annotation            \\
    OAM-TCD~\citep{veitchmichaelis2024oamtcd}   & Individual & Det.          & 280k    & ---      & 1 & \yes & Manual annotation (aerial)   \\
    VHRTrees~\citep{topgul2025vhrtrees}         & Individual & Det.          & 26k     & ---      & 1 & \yes & Manual annotation            \\
    RWDS~\citep{alemadi2025rwds}                & Individual & Det.          & \pending{--}    & ---      & 1 & \yes & Manual annotation            \\
    \midrule
    \multicolumn{8}{l}{\textit{Species benchmarks (individual, stand, plot, or patch level)}} \\
    \midrule
    TreeSatAI~\citep{ahlswede2023treesatai}     & Stand      & Species       & ---     & 50k      & 3 & \no  & Forest management records    \\
    PureForest~\citep{pureforest2024}           & Plot       & Species$^\S$  & ---     & 135k     & 2 & \no  & National forest inventory    \\
    Planted~\citep{planted2024}                 & Patch      & Species$^\S$  & ---     & 2.2M     & 3$^\ast$ & \no  & Plantation class records     \\
    Auto-Arborist~\citep{beery2022auto}$^\dagger$
                                                & Individual & Species       & ---     & 2.6M     & 2 & \no  & Municipal tree inventories   \\
    \midrule
    \textbf{Agroforestree (ours)}               & \textbf{Individual} & \textbf{Det.\ + Spec.} & \textbf{354k} & \textbf{23k} & \textbf{5} & \yes & \textbf{Manual (det.) + cross-view pipeline (spec.)} \\
    \bottomrule
  \end{tabular}}
  \smallskip
  \footnotesize $^\dagger$ Officially turned down May 27,
  2025~\citep{autoarborist_turndown}. $^\S$ Plantation/monospecific stand
  level, not individual tree. $^\ast$ Planted uses 5 satellite sources
  aggregated at patch level.
\end{table}

\begin{figure}[t!]
  \centering
  \begin{minipage}[t]{0.64\linewidth}
    \vspace{0pt}
    \begin{subfigure}[t]{0.48\linewidth}
      \includegraphics[width=\linewidth]{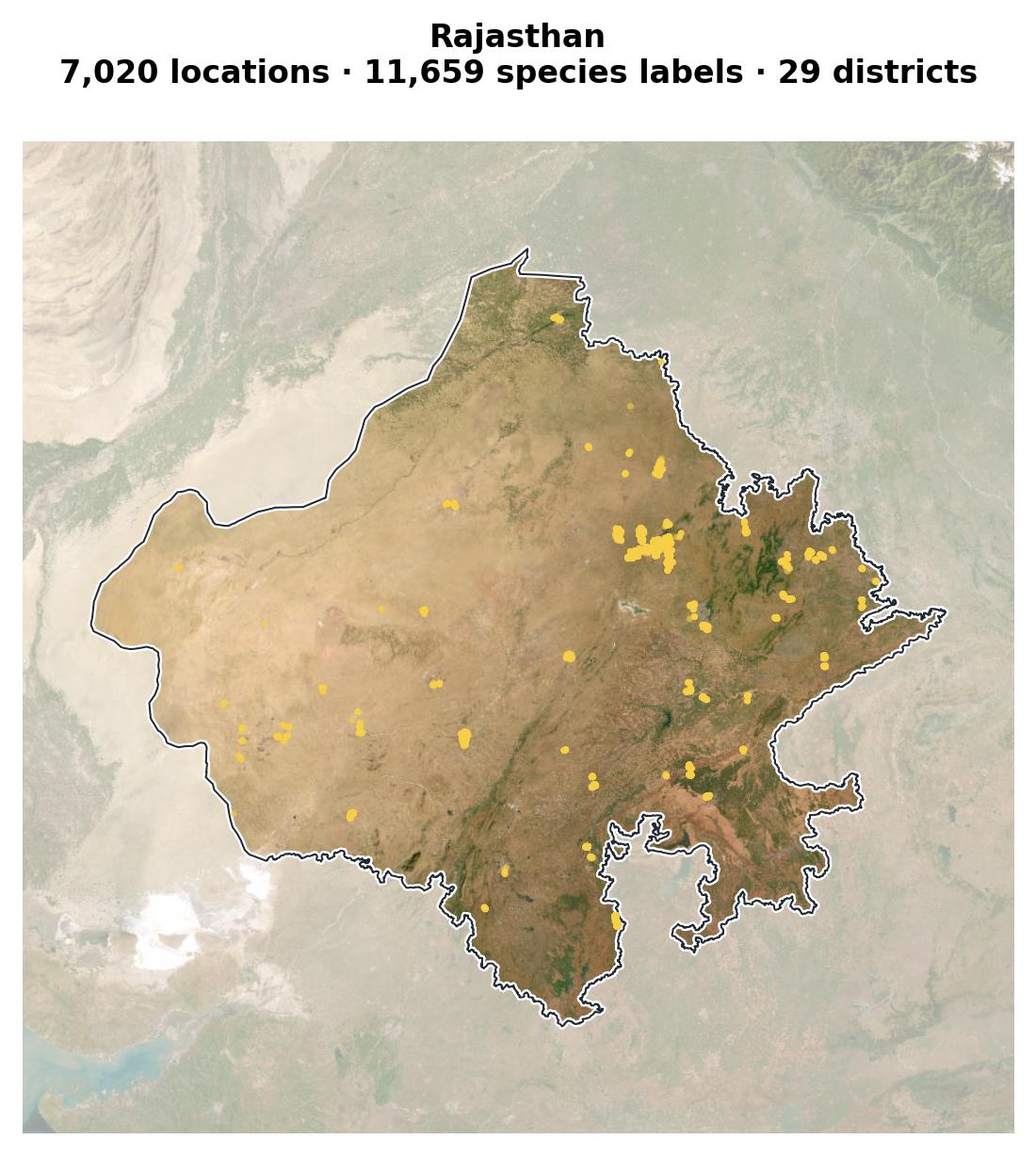}
      \caption{}
    \end{subfigure}
    \hfill
    \begin{subfigure}[t]{0.48\linewidth}
      \includegraphics[width=\linewidth]{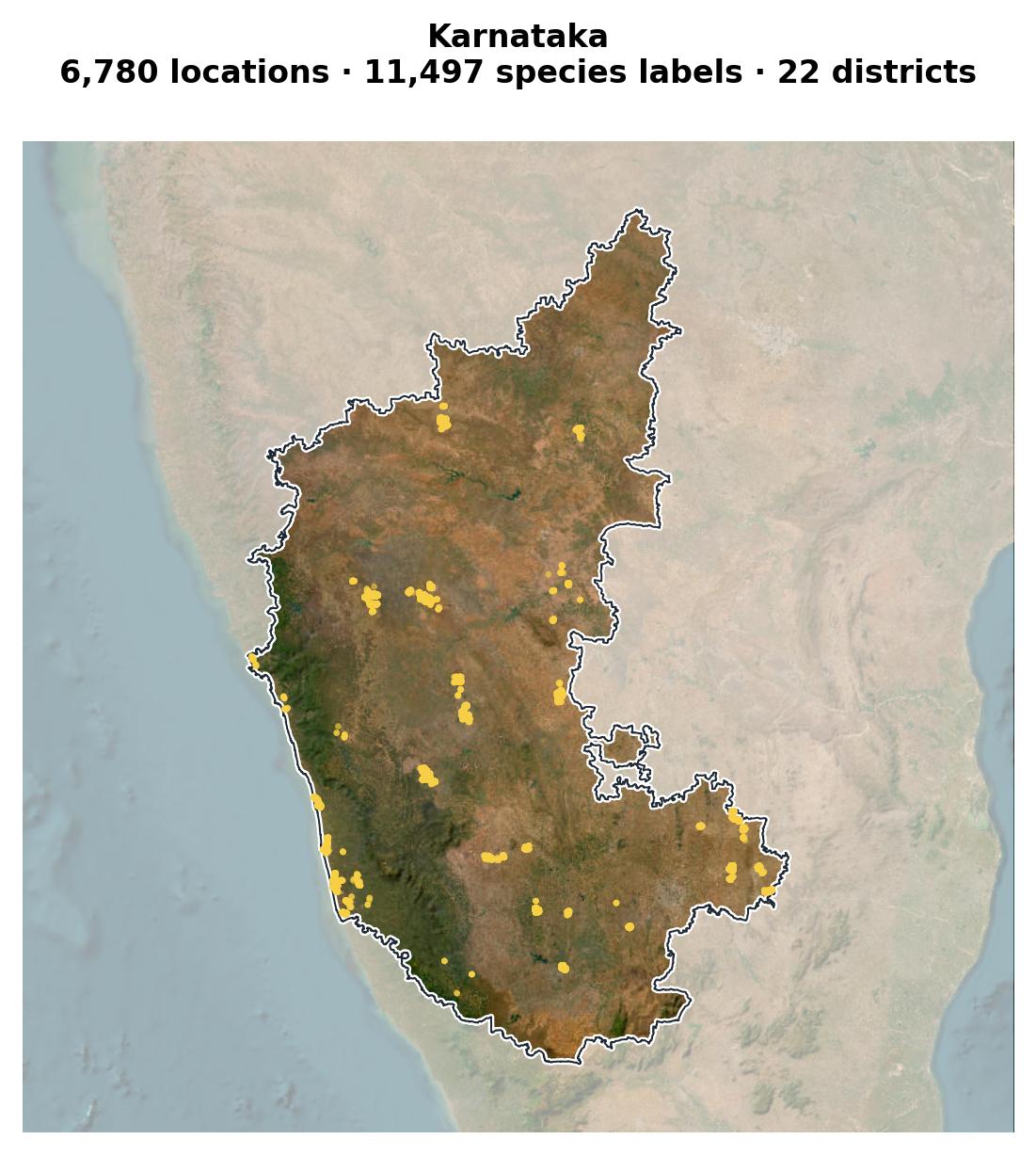}
      \caption{}
    \end{subfigure}

    \vspace{4pt}

    \begin{subfigure}[t]{\linewidth}
      \includegraphics[width=\linewidth]{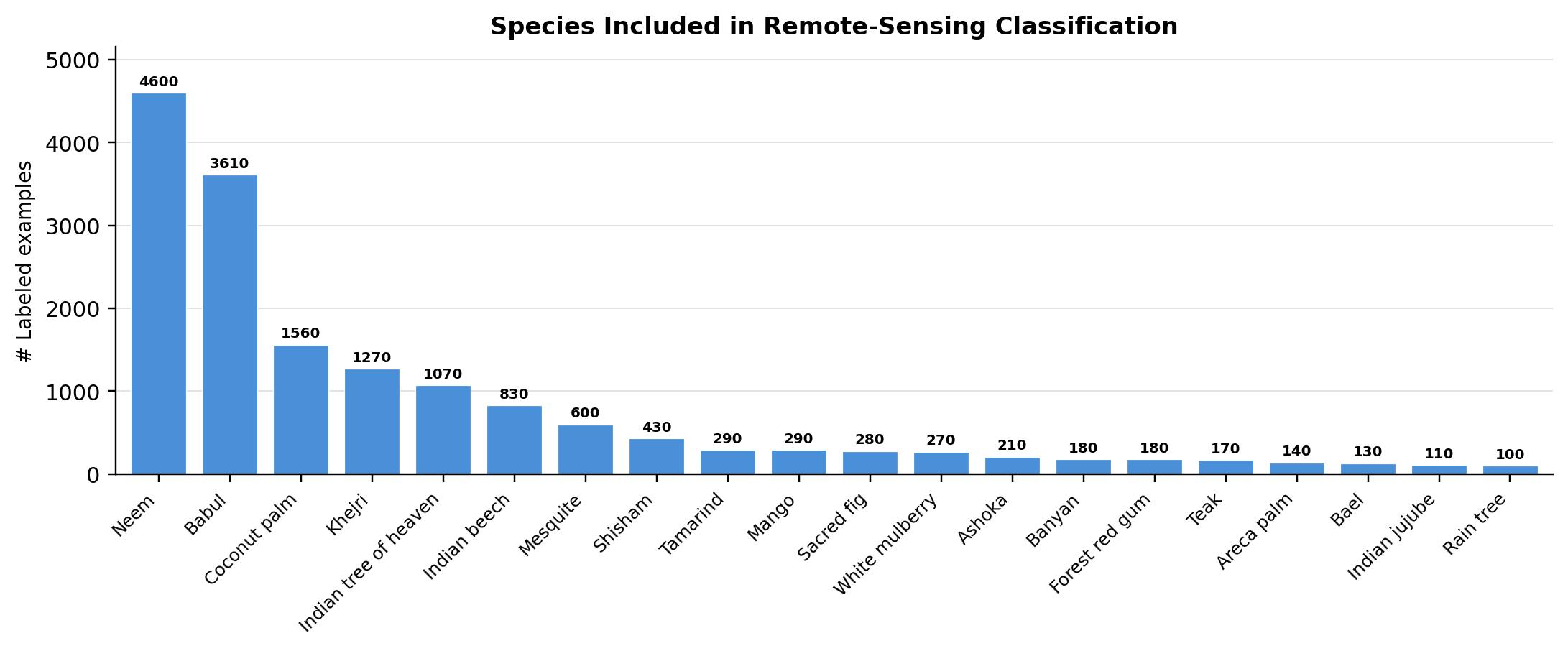}
      \caption{Species counts for remote-sensing classification.}
    \end{subfigure}
  \end{minipage}
  \hfill
  \begin{minipage}[t]{0.34\linewidth}
    \vspace{0pt}
    \begin{subfigure}[t]{\linewidth}
      \centering
      \includegraphics[height=0.40\textheight,keepaspectratio]{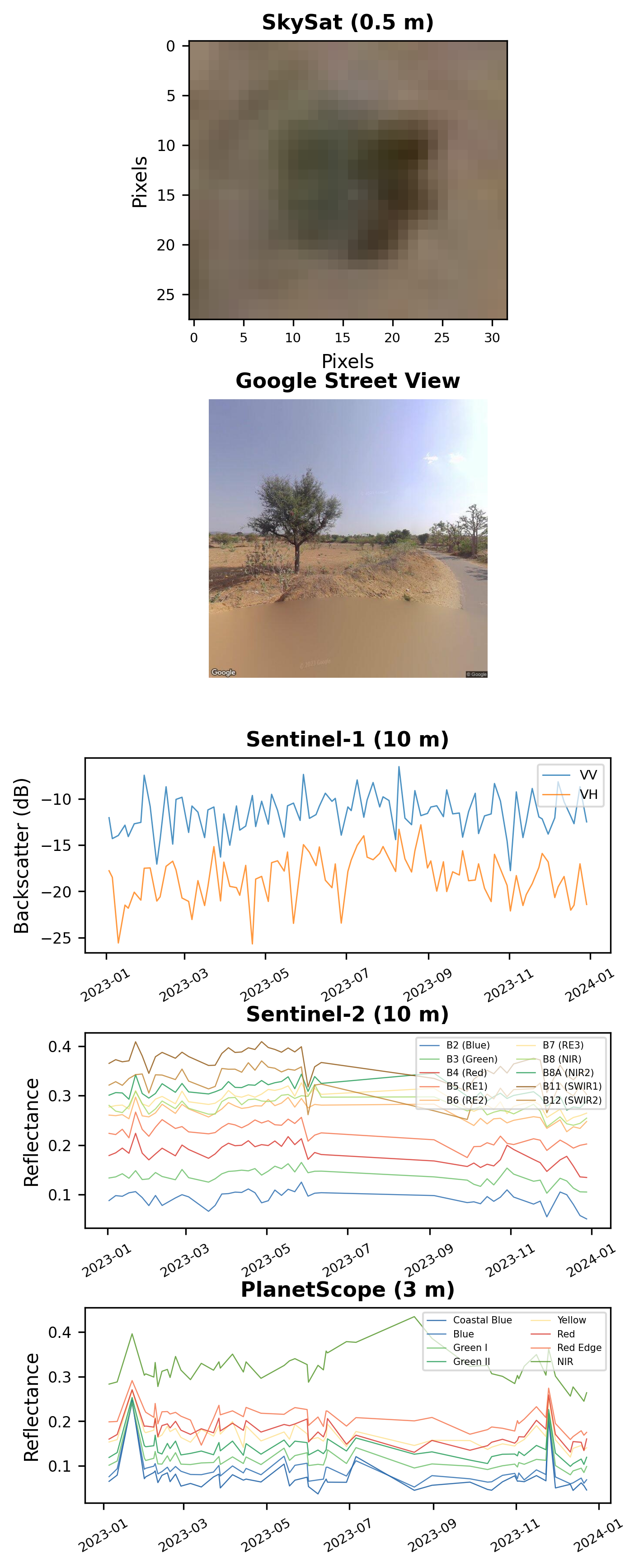}
      \caption{All five modalities for one tree.}
    \end{subfigure}
  \end{minipage}

  \caption{\textbf{Agroforestree species release at a glance.}
  The 23{,}156 species-labeled trees span 2 Indian states (Rajasthan + Karnataka,
  8 agroclimatic zones). Each tree is linked to 5 coregistered
  modalities at the same geolocation. Panel (d) shows all five for a
  single tree: 50\,cm SkySat satellite crop, Google Street View
  panorama, and Sentinel-1 SAR, Sentinel-2 multi-spectral, and
  PlanetScope time series. Panel (c) shows the 20 species used in
  remote-sensing classification.}
  \label{fig:dataset}
\end{figure}

\paragraph{A scalable labeling pipeline, demonstrated on agroforestry.}
We present \textbf{Native Useful Tree Mapping from Ground and Space
(NUTMGS)}, a scalable labeling pipeline that links individual-tree
detections in high-resolution satellite imagery to street-view images of
the same trees, enabling expert species annotation without field
inventories or municipal precursor data. The resulting labels cost
approximately 2\textcent{} per tree --- roughly three orders of magnitude
cheaper than field inventory --- while remaining tied to single-tree
geolocations and multimodal remote-sensing observations. We
demonstrate the pipeline on agroforestry trees in India, producing two
linked Agroforestree releases (Table~\ref{tab:comparison}): a
continental-scale detection set (353{,}644 crowns across 20 Indian
states) and a multimodal species subset (23{,}156 expert
species-labeled trees in Rajasthan and Karnataka, each linked to five
coregistered modalities). The detection annotations train the detector
that powers the species pipeline, and the species subset supports the
central evaluation: how well street-view imagery, high-resolution
satellite imagery, satellite time series, and foundation models identify
tree species when labels are available at individual-tree scale.

NUTMGS points to a path to mapping any tree species visible from the
ground and from space, using street-view imagery in place of field surveys as the
source of species labels. The approach rests on three claims, each of which
we test empirically. First, species are recognizable in street view:
BIOCLIP-2 reaches \GsvLoraMacroApTopFive{} AUPRC on the five most common species,
and AUPRC rises from \FewshotGsvLoraKOne{} with one label per species to \FewshotGsvLoraKOneZeroZeroZero{} with
1{,}000 (Figure~\ref{fig:fewshot}). Second, street-view labels
can supervise satellite classifiers: models trained on labels predicted by
a street-view classifier retain 92\% of the accuracy of human-labeled
training on the five most common species (Table~\ref{tab:main}), and Sentinel-2
models beat a location-only model (SINR) by 0.037
AUPRC on average under spatially blocked evaluation. Third, satellite accuracy grows predictably with labels and
shows no plateau within the range we observe. A log-linear fit to up to
1{,}000 labels per species predicts full-data accuracy to within 0.02 average
precision (Figure~\ref{fig:fewshot}). For rare species, where labels are scarcest, our
supersampling experiments show that these labels can be collected
efficiently: ranking candidate trees with satellite and street-view models
finds rare-species trees 39 times more often than random sampling
(Figure~\ref{fig:supersampling}). Together, these results point toward a single framework for
mapping tree species at global scale. The ground imagery need not come
from Google Street View: a GPS-tagged consumer 360\textdegree\ camera,
carried on foot or mounted on a vehicle, collects it cheaply, including
along farm paths and forest trails that Street View does not reach. It is
needed only until each target species has enough labels; satellite models
trained on those labels can then map that species wall to wall.

\paragraph{Contributions.}
\begin{enumerate}
  \item \textbf{NUTMGS, a scalable labeling pipeline} that produces
    individual-tree species labels across 5 coregistered modalities
    (GSV, 50\,cm SkySat, 3\,m PlanetScope, 10\,m Sentinel-2,
    10\,m Sentinel-1) via cross-view geolocalization from satellite
    detections to GSV imagery. The pipeline runs wherever
    street-view coverage exists, or wherever ground imagery can be
    collected, and enables species labels for understudied species and
    regions inaccessible to existing methods.
  \item \textbf{Agroforestree, a multimodal dataset} for training and
    evaluating individual-tree detection and species identification
    across these modalities, far exceeding any existing benchmarks (Table~\ref{tab:comparison}), with 353{,}644 tree detections and 23{,}156 expert species labels. While some existing benchmarks have more labels for species, Agroforestree
    has more coregistered modalities per tree than any prior dataset
    (5 vs.\ 3 maximum, Table~\ref{tab:comparison}) and covers species
    unreachable by approaches that depend on municipal inventories or
    forest management records.
  \item \textbf{Evidence that ground-level labels can scale satellite
    species mapping.} We show that species recognition in street-view
    imagery improves steadily with labels; that street-view labels,
    including labels predicted by a street-view classifier with no human
    annotation, can supervise satellite species classifiers; that
    satellite accuracy grows predictably with labels without plateauing;
    and that model-guided supersampling finds rare-species trees far
    more often than random sampling.
  \item \textbf{Foundation-model evaluation} across the three tasks
    required for end-to-end species mapping: individual-tree detection,
    species identification from ground-level imagery, and species
    identification from remote sensing. We find that, apart from BIOCLIP-2
    on street-view imagery, frontier
    foundation models (BIOCLIP, DINOv3, Grounding DINO, PRESTO,
    TESSERA, AlphaEarth) do not significantly outperform task-specific
    baselines, exposing a gap between FM
    claims on existing benchmarks and performance on underrepresented
    species and geographies.
\end{enumerate}

\begin{figure}[b!]
  \centering
  \includegraphics[width=\linewidth]{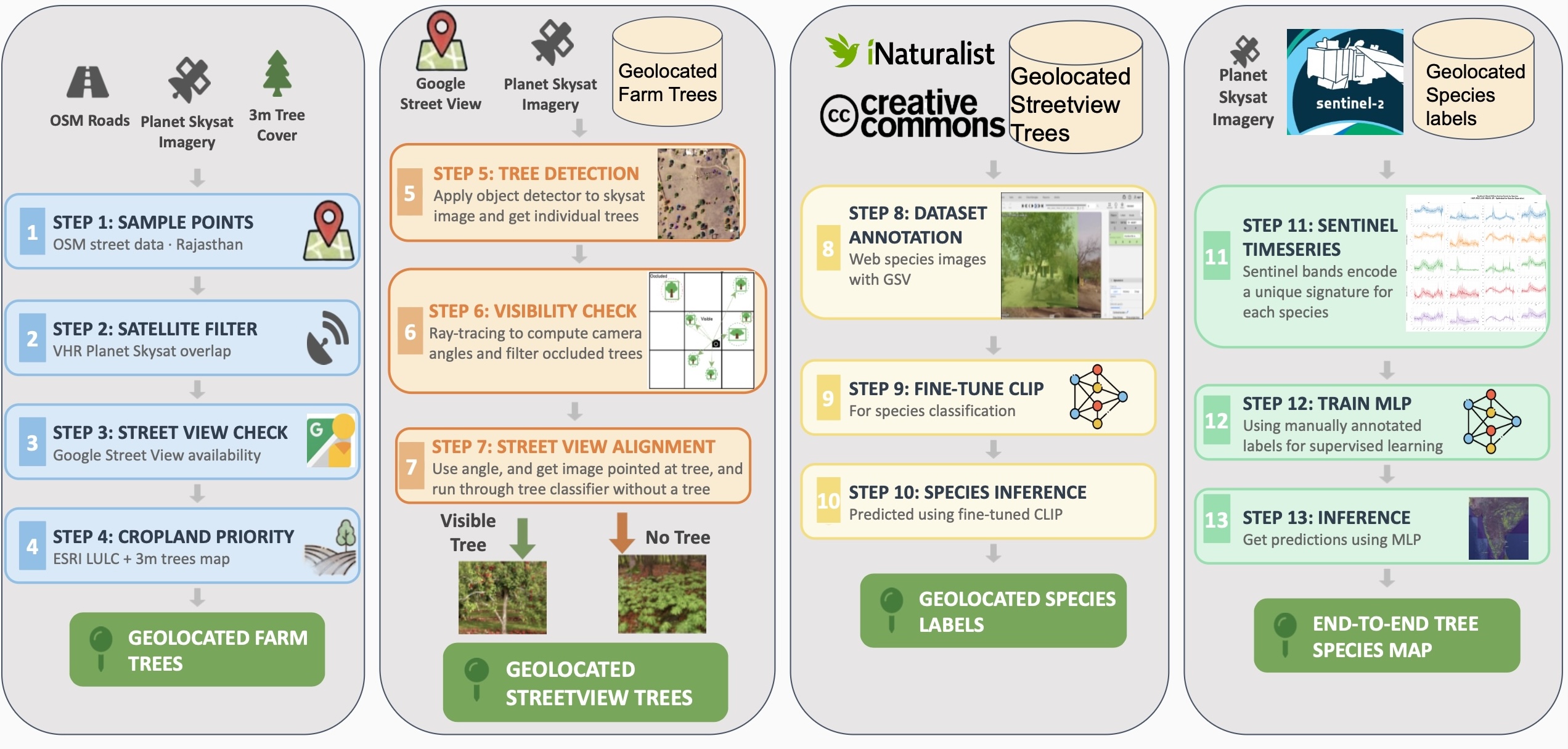}
  \caption{\textbf{The NUTMGS construction pipeline.} Starting from a
  trained tree detector, NUTMGS selects detected farm trees near roads,
  retrieves matched street-view images, obtains expert species labels,
  and links each labeled tree to satellite modalities for wall-to-wall
  mapping.}
  \label{fig:pipeline}
\end{figure}

\section{Related Work}
\label{sec:related}

Tree monitoring benchmarks fall into two families, as summarized in
Table~\ref{tab:comparison}.

\paragraph{Individual-tree detection benchmarks.}
NEON~\citep{weinstein2019individual} provides $\sim$31k annotated trees
across 22 US sites in aerial imagery. OAM-TCD~\citep{veitchmichaelis2024oamtcd}
contains ${\sim}280$k crowns in 10\,cm aerial
imagery. VHRTrees~\citep{topgul2025vhrtrees} (${\sim}26$k, T\"urkiye) and
RWDS~\citep{alemadi2025rwds} (multi-region, with geographic shift splits)
use satellite VHR but at smaller scale. ReforesTree~\citep{reiersen2022reforestree}
contains $\sim$4.6k Ecuador drone trees. All provide detection labels
only, in a single modality, without species. Agroforestree is larger
than prior open individual-tree detection benchmarks (353k crowns
vs.\ 280k in OAM-TCD) and, unlike the largest prior dataset, is derived
from 50\,cm satellite imagery rather than airborne imagery. This matters
because satellite VHR is available at continental scale and on a repeat
basis, while airborne coverage is expensive and geographically uneven.

\paragraph{Tree species benchmarks.}

TreeSatAI~\citep{ahlswede2023treesatai} provides 50k patches with
aerial + Sentinel-1/2 for 20 European tree species, labeled from Lower
Saxony forest management records.
Planted~\citep{planted2024} provides 2.2M patches across 41 countries
and 5 satellite sources, but labels are at the plantation level.
PureForest~\citep{pureforest2024} provides 18 French species at the
monospecific plot level. None of the above support individual-tree downstream use.
Auto-Arborist~\citep{beery2022auto} pairs
GSV with aerial imagery for $\sim$2.6M trees across 23 North American
cities, labeled to 344 genera, and served the urban forestry research
community before being turned down by Google in May
2025~\citep{autoarborist_turndown}. Its labeling paradigm of
joining existing municipal tree censuses to imagery cannot extend
to regions without municipal inventories, which is the majority of the
world's agroforestry landscapes. Agroforestree differs from prior
species benchmarks by linking five coregistered modalities to each
individual tree and by sourcing labels through a pipeline that can
extend to new rural regions without field inventories, municipal
censuses, forest management records, or plantation databases. The
modality linkage matters because individual-tree species mapping needs
both a precise tree-level label and remote-sensing views suitable for
wall-to-wall prediction. Datasets with Sentinel-2 plus aerial imagery
but no individual-tree ground label, such as TreeSatAI, cannot validate
species at the crown level, while datasets with GSV plus aerial imagery,
such as Auto-Arborist, do not connect labels to the satellite time
series needed for regional mapping outside urban inventories.

\paragraph{Supervision sources for tree species ID.}
Existing methods for sourcing species labels from imagery are not
sufficient for individual-tree multimodal species mapping because they do
not provide geometrically precise tree-level labels.
iNaturalist~\citep{inaturalist} is the dominant
public species-ID corpus and trains BIOCLIP~\citep{stevens2024bioclip},
but its reported coordinates identify where an observation was made, not
necessarily the crown or remote-sensing pixel corresponding to the
labeled tree. A well-documented North American and developed-area
bias~\citep{diCecco2021,inat_north_america_bias} further leaves trees
in smallholder landscapes sparse. \citet{laguartasoler2024combining}
showed that street-view imagery can scale crop-label collection for
satellite crop mapping: a roadside image can identify the crop grown in
a nearby field, and that label can train a field- or pixel-level
satellite classifier. This works because many field-crop settings have
large, spatially coherent fields where a small geolocation error usually
preserves the crop label. The same assumption breaks in agroforestry and
other polyculture systems. A single field can contain multiple tree
species and crops, adjacent crowns can belong to different species, and
the remote-sensing unit differs by modality, from sub-meter SkySat boxes
to 10\,m Sentinel pixels. Mapping species and crop composition in these
systems therefore requires geometrically precise labels attached to
individual plants, not only to nearby fields or street-view locations.

\paragraph{Foundation models for tree mapping.}
Vision and geospatial foundation models are increasingly evaluated on
remote-sensing benchmarks, but tree-species evaluation remains narrow.
DINOv3~\citep{simeoni2025dinov3} and Grounding
DINO~\citep{zhao2023grounding} provide generic vision backbones for
detection. Geospatial foundation models such as
PRESTO~\citep{tseng2023lightweight}, TESSERA~\citep{tessera2025}, and
AlphaEarth~\citep{alphaearth2025} provide pretrained Earth-observation
embeddings. TESSERA evaluates tree-species classification on
TreeSatAI~\citep{ahlswede2023treesatai}, but existing evaluations remain
concentrated in temperate, data-rich settings. No prior benchmark tests
whether these models transfer to tropical individual-tree species in
agroforestry landscapes, because geometrically precise multimodal labels
for that setting did not exist. Agroforestree fills this evaluation gap.

\begin{figure}[H]
  \centering
  \begin{subfigure}[t]{0.48\linewidth}
    \centering
    \includegraphics[height=0.17\textheight]{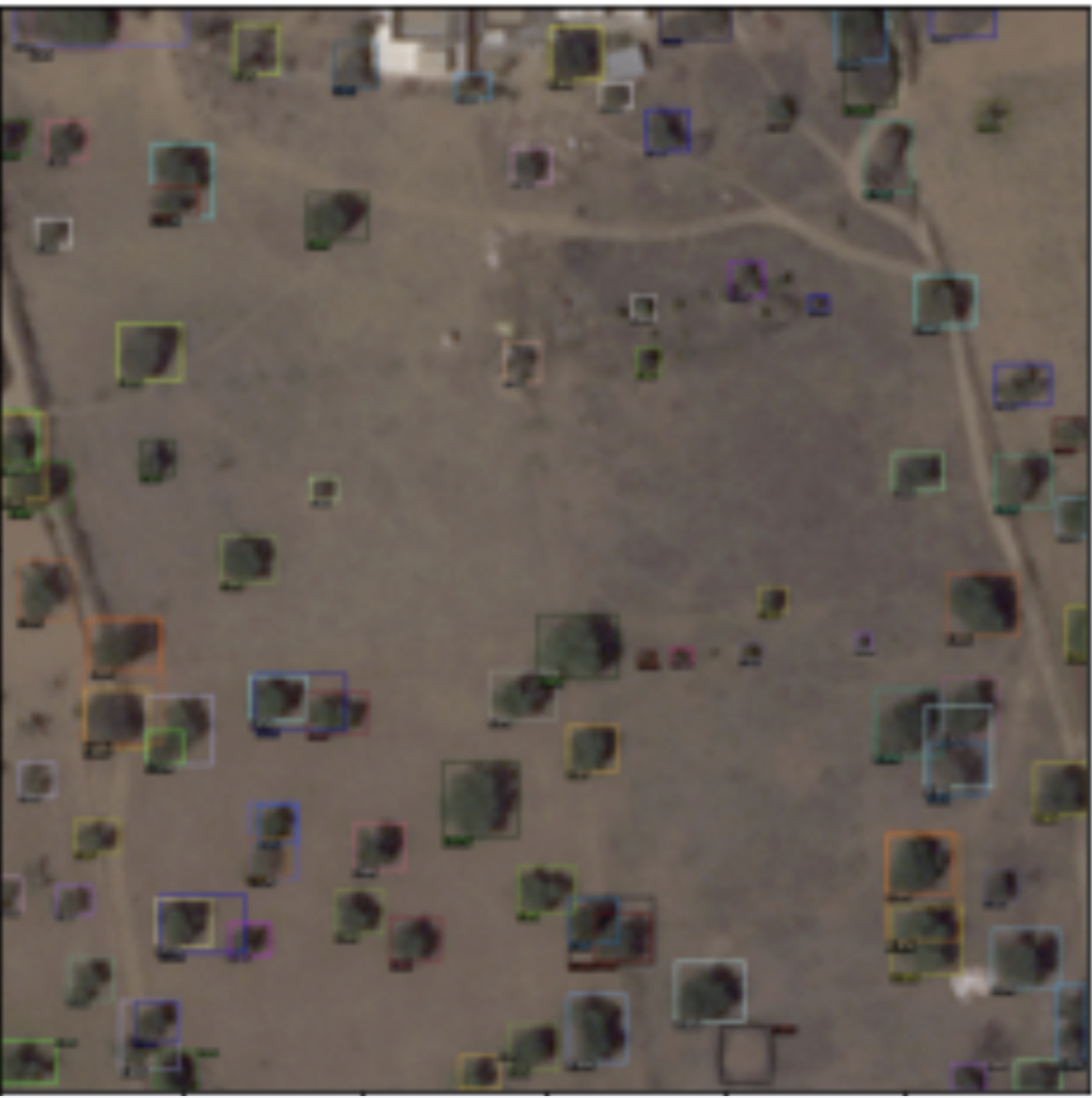}
    \caption{Example tree detections.}
  \end{subfigure}\hfill
  \begin{subfigure}[t]{0.48\linewidth}
    \centering
    \includegraphics[height=0.17\textheight]{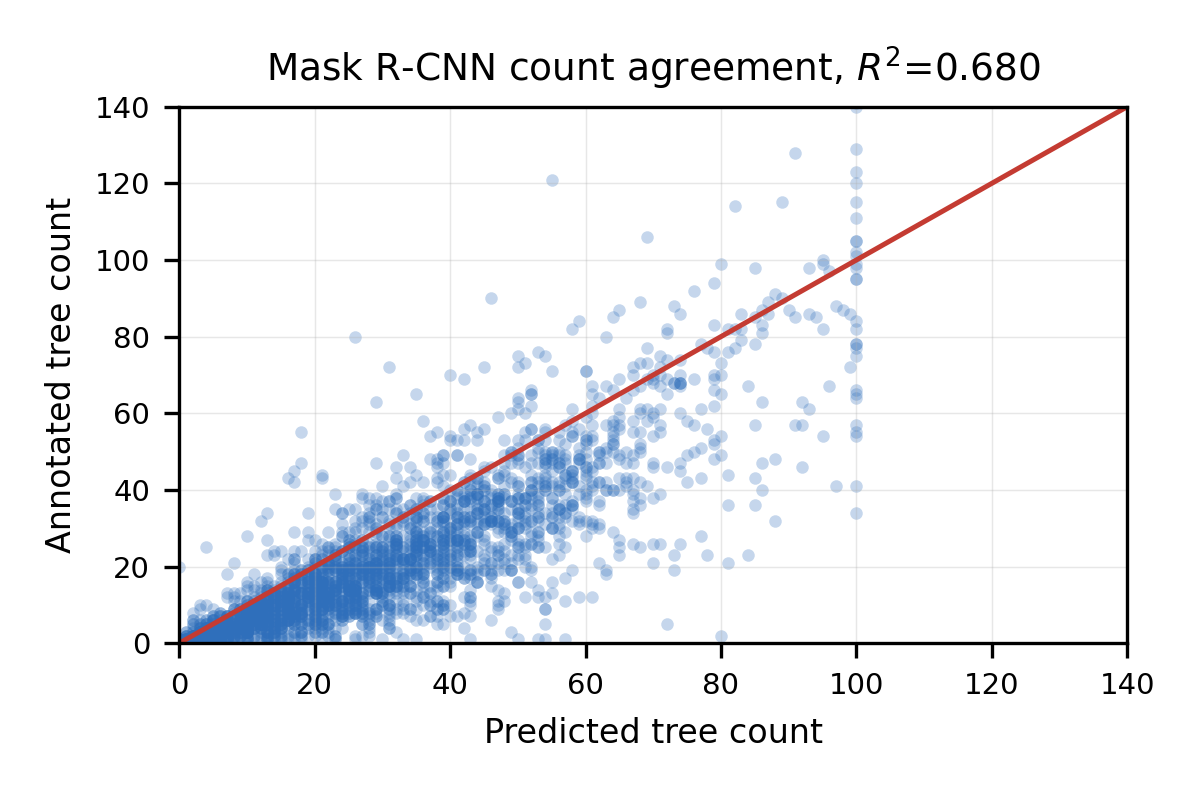}
    \caption{Predicted versus observed tree counts.}
  \end{subfigure}
  \caption{\textbf{Tree detection examples and count agreement.}
  Detection outputs are shown alongside Mask R-CNN predicted-versus-observed
  tree counts from the state-balanced validation bundle before the
  quantitative detection benchmark.}
  \label{fig:detection_examples_counts}
\end{figure}

\begin{table}[t!]
  \centering\scriptsize
  \caption{State-balanced tree detection performance. Metrics are
  computed separately within each validation state and macro-averaged
  across the 17 states with at least 10 validation images
  ($n{=}2{,}693$ images, 61{,}550 annotated trees). AP$_{50}$ uses COCO
  protocol. Precision and recall use detections thresholded at score 0.3
  and IoU 0.5 matching. Count $R^2$ is squared Pearson correlation
  between per-image annotated and predicted tree counts. Crown RMSE is
  converted to meters using the 0.5\,m SkySat pixel size.}
  \label{tab:detection}
  \resizebox{\linewidth}{!}{%
  \begin{tabular}{lrrrrr}
    \toprule
    Model & AP$_{50}$ & Precision & Recall & Count $R^2$ & Crown RMSE (m) $\downarrow$ \\
    \midrule
    Faster R-CNN          & \textbf{63.8} & 0.527 & 0.720 & 0.775 & 2.43 \\
    Mask R-CNN            & 63.4 & \textbf{0.552} & 0.697 & 0.775 & 2.30 \\
    Grounding DINO        & 41.0 & 0.336 & \textbf{0.725} & \textbf{0.777} & 2.24 \\
    Plain-DETR            & 41.8 & 0.359 & 0.681 & 0.684 & 2.27 \\
    Plain-DETR + DINOv3   & 44.5 & 0.372 & 0.684 & 0.721 & \textbf{2.22} \\
    \bottomrule
  \end{tabular}}
\end{table}

\section{Methods and Data}
\label{sec:dataset}

Agroforestree consists of two linked releases. The detection release
provides 353{,}644 individual tree crowns in coregistered satellite
imagery across India. NUTMGS then uses a detector trained on that release
to build the species release: a subset of detected crowns with matched
ground-view images, expert species labels, and links to four satellite
modalities. This design makes the benchmark internally consistent: the
detection data train the model used to find candidate trees, and every
species example is tied back to a specific detected crown. We describe
the pipeline first, then the resulting data.

Figure~\ref{fig:pipeline} shows the full NUTMGS (Native Useful Tree
Mapping from Ground and Space) construction pipeline:
first using the detector to identify farm trees near roads, then using
geolocation and ray tracing to retrieve street-view images pointed at
those trees, then obtaining species labels from the street-view images,
and finally linking those labels to satellite modalities for wall-to-wall
mapping.

\subsection{Individual-tree detection}
\label{sec:pipeline}

The detection release provides the satellite
foundation: 353{,}644 expert-annotated tree crowns across 20 Indian
states in 50\,cm Planet SkySat RGB imagery. Images were tiled into
400$\times$400 pixel chips (200\,m on a side), and annotators drew crown
segmentation masks for every tree using a shadow-present requirement to
distinguish trees from shrubs, following~\citet{brandt2020unexpectedly}.
Inter-annotator agreement was 86 AP, and field measurements from 38
plots indicated 94\% annotator recall. Both
bounding boxes and crown segmentation masks are released.

A Mask R-CNN~\citep{he2017mask} detector trained on the detection
annotations was applied to SkySat imagery around each sampled road location (Section~\ref{sec:sampling}).
NUTMGS retains detected farm trees near roads as candidates for
street-view matching. This step converts wall-to-wall satellite
imagery into a set of individual candidate crowns with geolocations.

\subsection{Sampling candidate locations}
\label{sec:sampling}

NUTMGS samples candidate locations along roads. For each district, it
draws up to 10{,}000 road nodes from OpenStreetMap, keeps those inside
SkySat coverage, and screens them by land cover. It samples these nodes
without replacement in batches spread across districts, and at each
location checks street-view availability and tree cover, then detects
trees in the SkySat imagery and checks their visibility from the road.
Each production run set a target of 20{,}000 images per district; no
district reached it, so every run ended when its pool of candidate
locations was exhausted. Successive runs covered further sets of SkySat
scenes in Rajasthan and Karnataka, plus runs stratified by agroclimatic
zone, until the SkySat imagery available in both states had been used.
Appendix Figure~\ref{fig:funnel} shows the resulting funnel.

\subsection{Matching trees to street-view images}

For each candidate crown, NUTMGS searches nearby Google Street View
panoramas, uses geolocation and ray tracing to point the camera toward
the tree, and filters cases where another detected crown occludes the
target (Figure~\ref{fig:pipeline}). A street-view image centered on
each surviving crown is retrieved, and a linear probe on CLIP trained
on 500 manually labeled images filters frames without a visible tree.
Manual validation on 7{,}380 pairs found 83.6\% of candidate
GSV-image/detected-crown matches contained the target tree, with
failure-mode analysis (occlusion, GPS drift, multiple-tree-in-line)
in Appendix~\ref{app:matching}.

\subsection{Species annotation}

Annotators expert in Indian agroforestry species applied species
labels to the retrieved GSV images (92\% inter-annotator agreement on
500 double-annotated images). These species are sparsely represented
in iNaturalist relative to temperate-zone tree species: each of the
top-5 Rajasthan species has tens to hundreds of iNat observations
globally, vs.\ tens of thousands for common North American and
European tree species~\citep{diCecco2021,inat_north_america_bias}.

\subsection{Linking labels to satellite data}

Each species-labeled tree anchors to its detection centroid and is
linked to 5 modalities at the same geolocation: Google Street View
(ground), 50\,cm SkySat (VHR satellite RGB), 3\,m PlanetScope
(HR multispectral time series), 10\,m Sentinel-2 (multi-spectral time series),
and 10\,m Sentinel-1 (SAR time series). This places each label at
sub-pixel accuracy across the PlanetScope/S2/S1 pixel grids, making
the labels usable for wall-to-wall satellite species mapping rather
than only patch-level image classification.

Each labeled tree is assigned to the 10\,m Sentinel-2 pixel that contains
it; 95.7\% of crown centroids fall inside the sampled pixel (median
4.0\,m from its center). Each pixel carries one species label, one
street-view image and one SkySat crop. Sentinel-2 surface reflectance
(10 bands plus NDVI, Cloud Score+ masking), Sentinel-1 (VV, VH and their
difference in dB) and PlanetScope (4-band surface reflectance plus NDVI,
UDM2 masking) are composited into 48 semi-monthly medians over
2022--2023, with empty periods interpolated. AlphaEarth, Presto and
TESSERA embeddings are sampled at the same pixel.

\subsection{Resulting species dataset}
\label{sec:artifacts}

NUTMGS uses a detector trained on the detection release as the entry
point for the species benchmark (Figure~\ref{fig:dataset}). The resulting release contains 23{,}156
expert-labeled trees in Rajasthan and Karnataka, each linked to the same
five modalities at a single detected-crown geolocation: Google Street
View, SkySat, PlanetScope, Sentinel-2, and Sentinel-1. This paired
structure lets the benchmark support both individual-tree detection and
per-tree species identification across ground-view and satellite
modalities. Of these trees, the 17{,}671 of the original collection are
used in all experiments in this paper (16{,}123 of the 19 modeled species
and 1{,}548 of other species, kept as negatives); the 5{,}485 trees
labeled after the benchmark was fixed are released for future work. Appendix~\ref{app:qa} reports quality checks for
each stage of the pipeline.

\subsection{Evaluation protocol}
\label{sec:protocol}

Species experiments group pixels into 10\,km blocks, the range of species
co-occurrence, and assign blocks to five folds. Within each training fold,
held-out blocks are used to select checkpoints and late-fusion weights,
and each test fold is scored once. Metrics are computed on pooled
out-of-fold predictions and averaged over three model seeds. Model and
preprocessing details are in Appendix~\ref{app:methods}.

\begin{table*}[t]
\centering
\scriptsize
\setlength{\tabcolsep}{3.5pt}
\begin{tabular}{llcccc}
\toprule
Input & Model & AP (19) & AP (top 5) & Top-1 (19) & Top-1 (top 5) \\
\midrule
\multicolumn{6}{l}{\textit{Ground-level imagery}} \\
Street view (GSV) & BioCLIP-2 ViT-L/14 + LoRA & \textbf{0.442\,$\pm$\,0.001} & \textbf{0.746\,$\pm$\,0.003} & \textbf{0.658\,$\pm$\,0.001} & \textbf{0.753\,$\pm$\,0.002} \\
 & CLIP ViT-L/14 + LoRA & 0.335\,$\pm$\,0.006 & 0.697\,$\pm$\,0.005 & 0.618\,$\pm$\,0.003 & 0.746\,$\pm$\,0.003 \\
 & ViT-B/16 (ImageNet) + LoRA & 0.280\,$\pm$\,0.001 & 0.542\,$\pm$\,0.000 & 0.525\,$\pm$\,0.002 & 0.649\,$\pm$\,0.002 \\
 & ResNet-50 (ImageNet) & 0.287\,$\pm$\,0.010 & 0.612\,$\pm$\,0.019 & 0.557\,$\pm$\,0.007 & 0.671\,$\pm$\,0.008 \\
\midrule
\multicolumn{6}{l}{\textit{Overhead VHR imagery}} \\
SkySat (0.5\,m RGB) & BioCLIP-2 ViT-L/14 + LoRA & 0.084\,$\pm$\,0.001 & 0.240\,$\pm$\,0.003 & 0.331\,$\pm$\,0.002 & 0.440\,$\pm$\,0.002 \\
 & CLIP ViT-L/14 + LoRA & 0.085\,$\pm$\,0.001 & \textbf{0.242\,$\pm$\,0.004} & 0.328\,$\pm$\,0.002 & 0.436\,$\pm$\,0.002 \\
 & ViT-B/16 (ImageNet) + LoRA & \textbf{0.086\,$\pm$\,0.001} & 0.241\,$\pm$\,0.002 & \textbf{0.332\,$\pm$\,0.002} & \textbf{0.441\,$\pm$\,0.003} \\
 & ResNet-50 (ImageNet) & 0.081\,$\pm$\,0.004 & 0.227\,$\pm$\,0.008 & 0.313\,$\pm$\,0.008 & 0.416\,$\pm$\,0.010 \\
\midrule
\multicolumn{6}{l}{\textit{Satellite time series}} \\
Sentinel-2 & TempCNN & \textbf{0.160\,$\pm$\,0.002} & \textbf{0.375\,$\pm$\,0.002} & \textbf{0.415\,$\pm$\,0.003} & \textbf{0.523\,$\pm$\,0.002} \\
 & TempCNN on GSV-model labels\textsuperscript{\dag} & 0.127\,$\pm$\,0.003 & 0.346\,$\pm$\,0.006 & 0.389\,$\pm$\,0.003 & 0.511\,$\pm$\,0.005 \\
 & TempCNN on zero-shot BioCLIP-2 labels\textsuperscript{\dag} & 0.100\,$\pm$\,0.002 & 0.290\,$\pm$\,0.005 & 0.207\,$\pm$\,0.003 & 0.262\,$\pm$\,0.004 \\
 & MLP & 0.140\,$\pm$\,0.005 & 0.343\,$\pm$\,0.001 & 0.234\,$\pm$\,0.002 & 0.237\,$\pm$\,0.005 \\
 & XGBoost & 0.123\,$\pm$\,0.004 & 0.321\,$\pm$\,0.003 & 0.305\,$\pm$\,0.013 & 0.361\,$\pm$\,0.016 \\
Sentinel-1 & TempCNN & \textbf{0.104\,$\pm$\,0.001} & \textbf{0.262\,$\pm$\,0.003} & \textbf{0.343\,$\pm$\,0.002} & \textbf{0.439\,$\pm$\,0.006} \\
 & MLP & 0.102\,$\pm$\,0.001 & 0.258\,$\pm$\,0.002 & 0.112\,$\pm$\,0.003 & 0.093\,$\pm$\,0.007 \\
 & XGBoost & 0.095\,$\pm$\,0.001 & 0.244\,$\pm$\,0.003 & 0.227\,$\pm$\,0.015 & 0.258\,$\pm$\,0.020 \\
PlanetScope & TempCNN & \textbf{0.160\,$\pm$\,0.001} & \textbf{0.376\,$\pm$\,0.004} & \textbf{0.415\,$\pm$\,0.003} & \textbf{0.523\,$\pm$\,0.003} \\
 & MLP & 0.131\,$\pm$\,0.002 & 0.339\,$\pm$\,0.005 & 0.225\,$\pm$\,0.002 & 0.236\,$\pm$\,0.005 \\
 & XGBoost & 0.123\,$\pm$\,0.001 & 0.327\,$\pm$\,0.009 & 0.311\,$\pm$\,0.007 & 0.370\,$\pm$\,0.011 \\
S1 + S2 & TempCNN & \textbf{0.159\,$\pm$\,0.002} & \textbf{0.374\,$\pm$\,0.002} & \textbf{0.415\,$\pm$\,0.002} & \textbf{0.525\,$\pm$\,0.004} \\
 & MLP & 0.143\,$\pm$\,0.005 & 0.349\,$\pm$\,0.007 & 0.234\,$\pm$\,0.006 & 0.236\,$\pm$\,0.008 \\
 & XGBoost & 0.124\,$\pm$\,0.002 & 0.328\,$\pm$\,0.008 & 0.307\,$\pm$\,0.007 & 0.362\,$\pm$\,0.003 \\
S1 + S2 + PS & TempCNN & \textbf{0.163\,$\pm$\,0.003} & \textbf{0.379\,$\pm$\,0.005} & \textbf{0.419\,$\pm$\,0.002} & \textbf{0.528\,$\pm$\,0.004} \\
 & MLP & 0.142\,$\pm$\,0.004 & 0.353\,$\pm$\,0.004 & 0.252\,$\pm$\,0.005 & 0.262\,$\pm$\,0.008 \\
 & XGBoost & 0.130\,$\pm$\,0.002 & 0.341\,$\pm$\,0.011 & 0.324\,$\pm$\,0.004 & 0.387\,$\pm$\,0.006 \\
\midrule
\multicolumn{6}{l}{\textit{Geospatial embeddings}} \\
AlphaEarth & MLP & \textbf{0.151\,$\pm$\,0.005} & \textbf{0.369\,$\pm$\,0.005} & 0.213\,$\pm$\,0.001 & 0.203\,$\pm$\,0.001 \\
 & XGBoost & 0.136\,$\pm$\,0.005 & 0.354\,$\pm$\,0.008 & \textbf{0.332\,$\pm$\,0.011} & \textbf{0.391\,$\pm$\,0.013} \\
Presto & MLP & \textbf{0.136\,$\pm$\,0.003} & \textbf{0.357\,$\pm$\,0.006} & 0.197\,$\pm$\,0.005 & 0.188\,$\pm$\,0.004 \\
 & XGBoost & 0.125\,$\pm$\,0.003 & 0.329\,$\pm$\,0.005 & \textbf{0.309\,$\pm$\,0.003} & \textbf{0.357\,$\pm$\,0.006} \\
Tessera & MLP & \textbf{0.148\,$\pm$\,0.002} & \textbf{0.346\,$\pm$\,0.004} & 0.183\,$\pm$\,0.005 & 0.166\,$\pm$\,0.009 \\
 & XGBoost & 0.123\,$\pm$\,0.002 & 0.312\,$\pm$\,0.007 & \textbf{0.299\,$\pm$\,0.001} & \textbf{0.351\,$\pm$\,0.002} \\
\midrule
\multicolumn{6}{l}{\textit{Location}} \\
Location & SINR & \textbf{0.123\,$\pm$\,0.002} & 0.303\,$\pm$\,0.005 & \textbf{0.355\,$\pm$\,0.005} & \textbf{0.457\,$\pm$\,0.005} \\
 & Coordinate network & 0.117\,$\pm$\,0.002 & \textbf{0.307\,$\pm$\,0.007} & 0.343\,$\pm$\,0.002 & 0.446\,$\pm$\,0.005 \\
\midrule
\multicolumn{6}{l}{\textit{Satellite + location}} \\
Sentinel-2 + location & S2 TempCNN + SINR (late fusion) & 0.165\,$\pm$\,0.002 & 0.383\,$\pm$\,0.000 & 0.422\,$\pm$\,0.004 & 0.535\,$\pm$\,0.003 \\
S1 + S2 + PS + location & TempCNN per sensor + SINR (late fusion) & \textbf{0.176\,$\pm$\,0.002} & \textbf{0.399\,$\pm$\,0.003} & \textbf{0.435\,$\pm$\,0.003} & \textbf{0.554\,$\pm$\,0.003} \\
\midrule
\multicolumn{6}{l}{\textit{Street view + satellite + location}} \\
GSV + satellite + location\textsuperscript{\ddag} & One model per input + SINR (late fusion) & 0.456\,$\pm$\,0.001 & 0.754\,$\pm$\,0.003 & 0.663\,$\pm$\,0.001 & 0.776\,$\pm$\,0.001 \\
\midrule
\multicolumn{6}{l}{\textit{Reference}} \\
Reference & Chance & 0.048 & 0.137 & 0.285 & 0.380 \\
\bottomrule
\end{tabular}
\caption{Species classification across inputs and models (10\,km blocked cross-validation, out-of-fold predictions on all 17{,}671 pixels; top-1 accuracy over the 16{,}123 pixels labeled with one of the 19 species). Values are the mean $\pm$ SD over $n=3$ model seeds (42/43/44) of the per-seed score; $\pm$ is training (seed) variation, not sampling uncertainty (location-group bootstrap intervals in Appendix). AP = average precision (area under the precision--recall curve), averaged over species (19 or the 5 most common). Top-1 accuracy: a pixel is correct if the highest-scoring species is its labelled species; chance always predicts \textit{Azadirachta indica}. MLP top-1 accuracy is low because its per-species scores come from independent models and are not comparable across species. \textsuperscript{\dag}Sentinel-2 TempCNN trained on labels predicted from street view (cross-fitted BioCLIP-2 LoRA model, or zero-shot BioCLIP-2) instead of human labels; tested on human labels. \textsuperscript{\ddag}Late fusion of S2, S1 and PlanetScope TempCNN, AlphaEarth, Presto and TESSERA XGBoost, GSV and SkySat BioCLIP-2 LoRA, and SINR. Bold: best model per input and metric. Per-species AUROC is in Appendix Table~\ref{tab:app-per-species-auroc}.}
\label{tab:main}
\end{table*}

\afterpage{\clearpage}

\section{Evaluation}
\label{sec:experiments}

Evaluation asks four questions. First, can the detector produce
reliable tree candidates across India, the entry point for NUTMGS?
Second, which modality carries usable species signal for individual
trees? Third, does species accuracy reliably improve with more labels,
both for GSV and for remote sensing? Fourth, how do foundation-model
approaches compare with task-specific baselines for detection, image
classification, and geospatial embeddings? \paragraph{Metrics.}
\emph{Detection} (Section~\ref{sec:exp-detection}) is scored with
AP$_{50}$, precision, recall, per-image count agreement and crown-size
error. \emph{Species identification}
(Sections~\ref{sec:exp-species}--\ref{sec:exp-fms}) is scored on pooled
out-of-fold predictions under 10\,km spatially blocked cross-validation
(Section~\ref{sec:protocol}), with two metrics:
\begin{itemize}
  \item \textbf{AUPRC} (area under the precision--recall curve), computed
    one-vs-rest for each species and averaged with equal weight across
    species. We report it over all 19 modeled species (\emph{all-19}) and
    over the five species with the most labels (\emph{common-5}: neem,
    babul, coconut, khejri and ailanthus). AUPRC measures how well a model
    ranks trees of a species above all other trees. Its random baseline
    equals the species' prevalence, so 0.10 is chance for a species making
    up 10\% of trees but 10$\times$ chance for one making up 1\%; Appendix
    Table~\ref{tab:per-species} gives each species' prevalence. Per-species
    AUROC, whose random baseline is 0.5 for every species, is in Appendix
    Table~\ref{tab:app-per-species-auroc}.
  \item \textbf{Top-1 accuracy}: the fraction of trees whose
    highest-scoring species, among all 19, is the true species. It is
    computed over the 16{,}123 trees of the 19 modeled species; the 1{,}548
    trees of other species are excluded. \emph{Common-5} top-1 accuracy
    restricts the same calculation to trees of the five common species.
    Always predicting the most common species (neem) gives 0.285 (all-19)
    and 0.380 (common-5).
\end{itemize}
We treat AUPRC as the primary metric because NUTMGS uses classifiers to
rank candidate trees for annotation and mapping
(Section~\ref{sec:exp-label-efficiency}): a model with modest accuracy but
high AUPRC still concentrates true trees at the top of the list.
Foundation models (Section~\ref{sec:exp-fms}) are compared with the
strongest supervised baseline for each task on the same metrics.

\subsection{Detection performance across India}
\label{sec:exp-detection}

\paragraph{Setup.}
We evaluate five detectors spanning convolutional and transformer
architectures: Faster R-CNN~\citep{ren2015faster},
Mask R-CNN~\citep{he2017mask}, Plain-DETR~\citep{lin2023plaindetr},
Grounding DINO~\citep{zhao2023grounding}, and frozen
DINOv3~\citep{simeoni2025dinov3} ViT-L with a Plain-DETR head.
Faster R-CNN, Mask R-CNN, and Grounding DINO are fully fine-tuned.
Plain-DETR and DINOv3+Plain-DETR are trained head-only per each model's
recommendation. We report India-level detection performance as a
state-balanced macro-average, computing each metric separately within
each state and then averaging across states so heavily sampled states do
not dominate the headline result. AP$_{50}$ counts a predicted crown as correct when it overlaps an
annotated crown with intersection-over-union (IoU) of at least 0.5. We use
this threshold rather than COCO's stricter average over IoU 0.5--0.95
because crown boundaries in 50\,cm imagery are ambiguous, and NUTMGS only
needs to locate each tree well enough to aim a street-view camera at it.
Appendix~\ref{app:detection} defines all detection metrics and what each
measures.

\paragraph{Main results.}
Table~\ref{tab:detection} reports state-balanced performance across the
17 validation states with at least 10 images. Faster R-CNN and Mask
R-CNN remain the strongest AP$_{50}$ detectors. Grounding DINO has high
recall and count agreement but substantially lower precision and AP,
indicating many extra detections. Crown-size error remains near
2.2--2.4\,m. Per-state AP$_{50}$ and count-agreement results are
reported in Appendix Tables~\ref{tab:detection_state_ap50}
and~\ref{tab:detection_state_count_r2}. These per-state metrics show
strong performance in most states, with a few difficult states pulling
down the overall average. Lower-performing cases, such as Karnataka, are
often dense, high-rainfall tree landscapes where individual crowns are
difficult to separate for both annotators and models.

\subsection{Species identification across modalities}
\label{sec:exp-species}

\paragraph{Setup.}
We compare four image-model families on both street-view and SkySat
inputs: a supervised ResNet-50 baseline, an ImageNet ViT-B/16 + LoRA,
CLIP+LoRA, and BIOCLIP-2+LoRA. For satellite time series,
we evaluate TempCNN, XGBoost and MLP classifiers on Sentinel-1, Sentinel-2,
PlanetScope, and fused time-series features. Finally, we evaluate
MLP and XGBoost classifiers on geospatial foundation-model embeddings from PRESTO,
TESSERA, and AlphaEarth. To test whether a modality adds information beyond \emph{where} a tree
is, we include location-only baselines that predict species from a
tree's latitude and longitude alone, with no imagery. Species have
geographic ranges, so location alone already narrows the likely species:
a tree in western Rajasthan is more likely to be an arid-zone species.
We use two location models, both trained only on our labels within each
training fold: \textbf{SINR}, the species range model architecture
of~\citet{cole2023sinr}, and a \textbf{coordinate network}, a small
multilayer perceptron on latitude, longitude, their sum and their
difference. We also evaluate \textbf{late fusion}, which combines the
species scores of several inputs, including location, using weights
chosen on held-out blocks (Section~\ref{sec:protocol}).
All rows use the same \nPixels{} pixels and the metrics defined at the
start of this section. Because one-vs-rest species labels are highly
imbalanced, AUPRC is more informative than accuracy: it evaluates
whether a model ranks true trees above background trees, which is the
first requirement for making high-precision candidate maps. Its random
baseline equals class prevalence, so an AUPRC of 0.10 is random for a
10\% species but 10$\times$ random for a 1\% species. We therefore
interpret satellite AUPRC both in absolute terms and as lift over
prevalence; Appendix Table~\ref{tab:per-species} reports per-species prevalence
alongside AUPRC.

\paragraph{Main results.}
Table~\ref{tab:main} summarizes the headline species
identification results across ground-level and satellite modalities.
GSV is the strongest single modality, reaching 0.75 common-5 AUPRC with
BIOCLIP-2+LoRA. For satellite-only mapping, multi-temporal features
outperform single-date SkySat RGB despite coarser spatial resolution
(0.38--0.40 vs.\ 0.24 common-5 AUPRC). TempCNN is the strongest
model for every time-series input, and Sentinel-2 and PlanetScope TempCNN
tie for the highest single-source satellite AUPRC (0.160). Both beat location alone (\LsinrMacroApAllOneNine{} for SINR), so
satellite time series carry species information beyond geography. Fusing Sentinel-1, Sentinel-2 and PlanetScope with location gives
the best satellite-only accuracy (\LateSTwoPlusSOnePlusPSPlusSINRMacroApAllOneNine{} AUPRC,
\LateSTwoPlusSOnePlusPSPlusSINRMacroApTopFive{} common-5 AUPRC,
\LateSTwoPlusSOnePlusPSPlusSINRTopOneAccAll{} top-1 accuracy). This suggests that temporal
resolution and late-fusion features matter more than spatial resolution
alone for many species. Absolute remote-sensing AUPRC values remain much
lower than GSV, but they should be read against species prevalence. This
is also why AUPRC is the right metric for the scaling loop: even before a
classifier is accurate enough for final mapping, a high-AUPRC model can
rank unlabeled trees so that new annotation batches are enriched for the
target species. For example, S1+S2+PlanetScope TempCNN reaches 0.15
AUPRC for tamarind, whose prevalence is only 1.7\%, a
9.4$\times$ lift over random. For areca palm, it reaches 0.22 AUPRC at
0.8\% prevalence, a 27.8$\times$ lift. Even for common species, where
lift is necessarily smaller, neem reaches 0.53 AUPRC at 26.0\%
prevalence and babul reaches 0.40 AUPRC at 20.4\% prevalence.
Appendix Table~\ref{tab:per-species} reports per-species prevalence and AUPRC for
each input.

\subsection{Label efficiency and scaling with species labels}
\label{sec:exp-label-efficiency}

We next test whether species classification improves predictably as
more positive labels are added, first for GSV and then for
remote-sensing models.

\begin{figure}[t!]
  \centering
  \includegraphics[width=\linewidth]{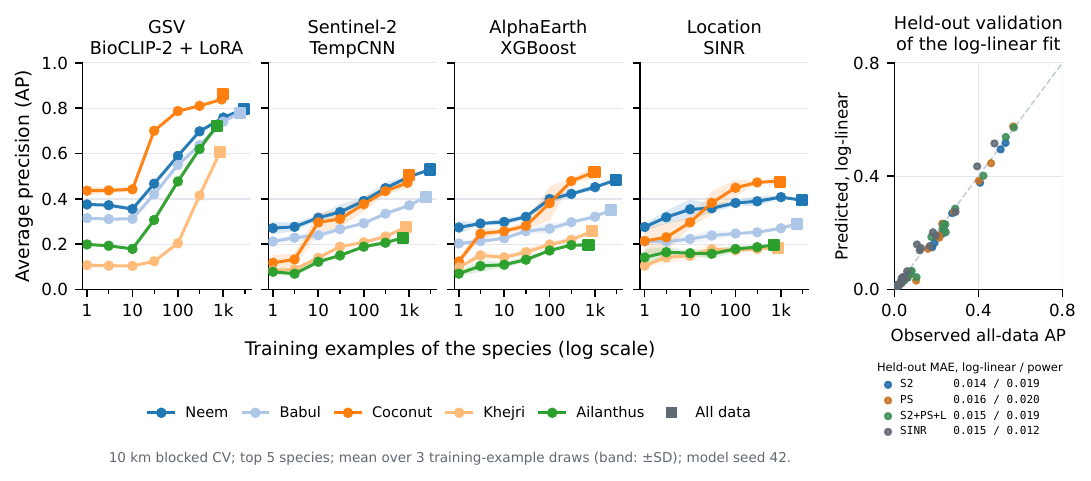}
  \caption{\textbf{Accuracy grows with the number of labeled examples.}
  Average precision for the five most common species as the number of
  training examples per species grows (log scale), for street view
  (BioCLIP-2 + LoRA), Sentinel-2 TempCNN, AlphaEarth XGBoost and location
  (SINR); squares mark the all-data result. Right: a log-linear fit to the
  few-shot points predicts each species' held-out all-data AP (mean
  absolute error for log-linear and saturating power-law fits in the key).
  10\,km blocked cross-validation; mean over three draws of the training
  examples (band: $\pm$SD); model seed 42.}
  \label{fig:fewshot}
\end{figure}

\paragraph{GSV scaling.}
Figure~\ref{fig:fewshot} shows that street-view
classification improves rapidly with modest species labels. For the 19
species, GSV BIOCLIP-2+LoRA mean AUPRC rises from \FewshotGsvLoraKOne{}
with one positive label per species to \FewshotGsvLoraKOneZeroZero{} with 100 labels, and reaches
\FewshotGsvLoraKOneZeroZeroZero{} with 1000 labels. For the highest-support species, the full
BIOCLIP-2+LoRA model reaches 0.75 common-5 AUPRC (Table~\ref{tab:main}).

\paragraph{Remote-sensing scaling.}
This pattern is operationally important because NUTMGS does not require
experts to label every detected tree. A small expert-labeled seed set can
train a strong street-view classifier, high-confidence predictions can
expand labels over the GSV candidate pool, and experts can focus on rare
or uncertain cases. Figure~\ref{fig:fewshot} tests the
second half of that loop for remote sensing. It shows the five most
common species from 1 to 1{,}000 labels for Sentinel-2 TempCNN,
AlphaEarth XGBoost and location. Accuracy increases with the number of labels across
species, and we do not observe accuracy plateauing for any species. This
demonstrates the value of NUTMGS: bridging the gap in labels across tree
species is also a route to bridging the gap in species-identification
accuracy for tree species maps.

\begin{figure}[t!]
  \centering
  \includegraphics[width=0.8\linewidth]{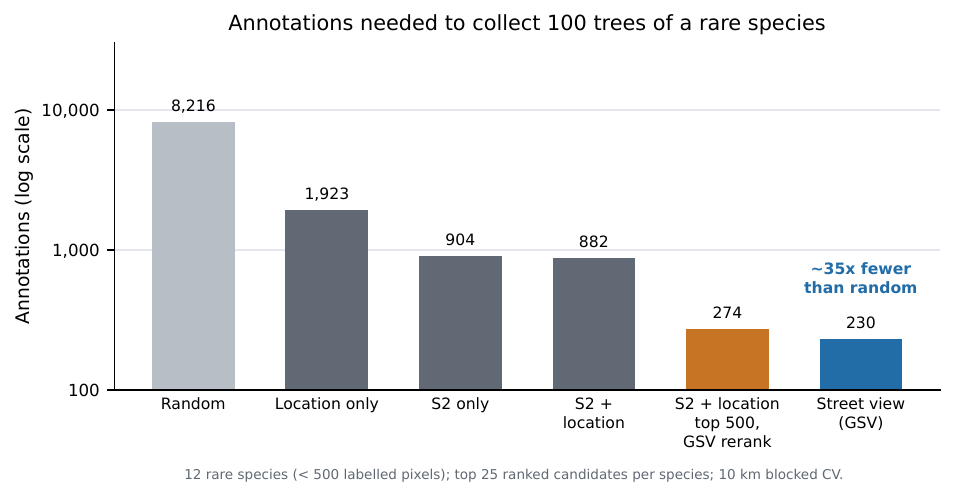}
  \caption{\textbf{Ranking candidates reduces the annotation needed for
  rare species.} Annotations needed to collect 100 trees of a rare species
  when experts label the top 25 ranked candidates per species, for the
  \nRareSpecies{} species with fewer than 500 labeled pixels (log scale).
  Rankers use out-of-fold predictions under 10\,km blocked
  cross-validation. Full results in Appendix
  Table~\ref{tab:app-supersampling}.}
  \label{fig:supersampling}
\end{figure}

\paragraph{Collecting rare species efficiently.}
NUTMGS does not require experts to label every detected tree. A model
trained on existing labels can rank unlabeled candidates so that new
annotation batches are enriched for a target species. We simulate this for
the \nRareSpecies{} species with fewer than 500 labeled pixels, using
out-of-fold predictions (Figure~\ref{fig:supersampling}). Random sampling
needs \supersampRandomPerHundred{} annotations to find 100 trees of a rare
species. Ranking with Sentinel-2 and location reduces this to
\SupersampStwolocKTwoFivePerHundred{}, and ranking with the street-view
model to \SupersampGsvKTwoFivePerHundred{}, a
\SupersampGsvKTwoFiveEnrichment{}-fold enrichment. Reranking a satellite
shortlist of 500 candidates with street view, which needs street-view
images only for the shortlist, needs \SupersampTwostageKTwoFivePerHundred{}.
Retraining Sentinel-2 + location on candidates selected this way raised
rare-species macro AP only slightly, from 0.066 to 0.071 with 1{,}000
ranked candidates. Ranking finds rare trees efficiently, but the current
satellite models need more than a few hundred extra examples per species
to turn them into accuracy.

\subsection{Foundation models still require in-domain labels}
\label{sec:exp-fms}

Across tasks, only BIOCLIP-2 substantially improves on its baseline, but
foundation models do not change the core ranking. For detection, Grounding DINO improves recall
but has much lower state-balanced AP$_{50}$ and precision than Faster
R-CNN or Mask R-CNN (Table~\ref{tab:detection}), while DINOv3 improves
Plain-DETR but does not close the gap to the convolutional detectors.
For image-based species classification, fine-tuned BIOCLIP-2
improves substantially over ResNet-50 on GSV (\GsvLoraMacroApAllOneNine{}
vs.\ \GsvResnetFiveZeroMacroApAllOneNine{} macro AP;
Table~\ref{tab:main}), but zero-shot BIOCLIP-2 identifies the species in
only \labelTopOneZeroShotPct\% of street-view images, against
\labelTopOneCrossfitPct\% after fine-tuning. This indicates that in-domain
labels have a larger impact on accuracy than the difference between
BIOCLIP-2 and a supervised ResNet baseline. SkySat foundation-model results are
mixed and remain weak in absolute AUPRC. For geospatial embeddings,
PRESTO, TESSERA, and AlphaEarth still do not beat the strongest
supervised TempCNN baseline in Table~\ref{tab:main}.
The main conclusion is that Agroforestree is not solved by substituting
larger pretrained models. Task- and modality-specific supervision still
dominates performance.

\section{Discussion}
\label{sec:discussion}

\paragraph{What Agroforestree enables.}
The main bottleneck for tree species mapping is not model architecture
alone, but the absence of precisely geolocated species labels at scale.
Agroforestree addresses this bottleneck by showing that NUTMGS can turn
sparse expert species knowledge into scalable labels for new tree
species. The evaluation shows that the required components are tractable:
individual-tree detection from SkySat works across Indian states
(Table~\ref{tab:detection}), and species classification is strongest
with ground-level imagery but satellite-only species ID is tractable.
Sentinel, PlanetScope, and combined Sentinel--PlanetScope time series
common-5 AUPRC outperform SkySat on the common-5 species despite coarser spatial resolution.

The key contribution is the individual-tree linkage across five
modalities. SkySat provides the spatial resolution needed to detect
individual crowns. GSV provides the visual detail needed for accurate
species labels. PlanetScope provides dense temporal sampling, Sentinel-2
adds spectral information, and Sentinel-1 provides cloud-robust radar
measurements. Together, these modalities make it possible to move from
expert labels on individual trees to wall-to-wall species mapping.

The larger goal is to make understudied agroforestry species measurable
enough for AI4Science. Species-resolved, longitudinal remote-sensing
data across environments would enable agronomic studies of which tree
and crop species farmers are actually using, climate studies of how
different species respond to heat and water stress, and ecological
studies of species populations that are otherwise invisible in public
data. Agroforestree provides the first step: a dataset and labeling
pipeline for building those species-level measurements in landscapes
where field inventories, municipal tree censuses, and existing
biodiversity platforms do not provide enough labels.

\paragraph{Limitations.}
NUTMGS is currently bottlenecked by SkySat and street-view coverage,
both of which are controlled by private providers. We reduce these
constraints by releasing authored 360\textdegree\ imagery and collection
protocols for ground views, and by releasing a public VHR satellite tree
detection dataset, but the dependency remains. Future work should reduce
this dependence by making individual-tree detection work from
PlanetScope-scale imagery with global coverage and by supporting
researcher-collected 360\textdegree\ imagery instead of GSV, and
eventually imagery from ground robots or drones, which would require
adapting the ray-tracing step to their viewpoints.

Species labels also follow a power-law distribution, which makes it
difficult to obtain enough positives for most species under natural
sampling. Ranking candidates with current models finds rare-species
trees far more often than random sampling (Figure~\ref{fig:supersampling}),
which makes collecting them affordable, though the satellite models gain
little from a few hundred extra examples per species.

Finally, current satellite species metrics are not yet sufficient for
operational maps for many species. The path to operational mapping is to
scale NUTMGS species by species, use GSV and expert labels to expand the
training set, and continue adding labels until satellite accuracy
plateaus at a map-ready level.

\section{Ethics and Broader Impact}
\label{sec:ethics}

\paragraph{Fairness and representation.} A central motivation for
Agroforestree is that existing tree species benchmarks exist only where
municipal tree inventories (Auto-Arborist) or forest management data
(TreeSatAI) already do, excluding the rural smallholder regions where
most agroforestry occurs. Producing individual-tree species labels from
street-view and VHR satellite coverage broadens the set of regions where
tree monitoring can be built.

\section*{Data and Code Availability}
We will release the species-identification dataset at
\url{https://source.coop/planet/agroforestry-tree-species-identification-india}
and the individual-tree detection dataset at
\url{https://source.coop/planet/agroforestry-individual-tree-detection-india}.
Code will be released at
\url{https://github.com/siddsach/SpeciesMapping}.

\bibliographystyle{plainnat}
\bibliography{refs}

\appendix

\section{Detection: additional results}
\label{app:detection}

\begin{table}[h]
  \centering\scriptsize
  \caption{Per-state AP$_{50}$ for the state-balanced detection
  benchmark. States with at least 10 validation images are included.}
  \label{tab:detection_state_ap50}
  \resizebox{\linewidth}{!}{%
  \begin{tabular}{lrrrrrr}
    \toprule
    State & Images & Faster R-CNN & Mask R-CNN & Grounding DINO & Plain-DETR & DINOv3+DETR \\
    \midrule
    Assam & 37 & 46.6 & 47.1 & 29.2 & 31.2 & 35.1 \\
    Bihar & 49 & 57.8 & 56.6 & 36.0 & 35.5 & 38.3 \\
    Chhattisgarh & 47 & 71.5 & 71.4 & 36.9 & 40.3 & 43.2 \\
    Goa & 53 & 58.8 & 59.3 & 32.0 & 34.3 & 36.4 \\
    Gujarat & 39 & 67.1 & 65.0 & 39.0 & 39.5 & 40.9 \\
    Haryana & 42 & 81.4 & 81.8 & 50.5 & 56.7 & 56.1 \\
    Jharkhand & 49 & 65.2 & 64.5 & 38.4 & 40.3 & 44.4 \\
    Karnataka & 1144 & 62.5 & 62.3 & 67.3 & 64.5 & 63.9 \\
    Madhya Pradesh & 58 & 67.0 & 65.8 & 42.3 & 42.6 & 45.8 \\
    Maharashtra & 48 & 65.7 & 62.9 & 40.1 & 41.2 & 43.7 \\
    Odisha & 41 & 69.5 & 69.6 & 40.4 & 44.3 & 48.1 \\
    Punjab & 51 & 60.6 & 62.3 & 34.5 & 34.6 & 37.8 \\
    Rajasthan & 805 & 69.4 & 69.8 & 73.1 & 66.7 & 69.2 \\
    Tamil Nadu & 42 & 61.9 & 63.1 & 38.1 & 38.1 & 41.2 \\
    Uttar Pradesh & 105 & 63.0 & 63.3 & 36.6 & 37.8 & 41.5 \\
    Uttarakhand & 50 & 65.8 & 65.3 & 32.2 & 33.9 & 35.6 \\
    West Bengal & 33 & 50.6 & 48.4 & 30.2 & 29.2 & 35.3 \\
    \bottomrule
  \end{tabular}}
\end{table}

\begin{table}[h]
  \centering\scriptsize
  \caption{Per-state tree-count $R^2$ for the state-balanced detection
  benchmark. Count $R^2$ is squared Pearson correlation between
  per-image annotated and predicted tree counts.}
  \label{tab:detection_state_count_r2}
  \resizebox{\linewidth}{!}{%
  \begin{tabular}{lrrrrrr}
    \toprule
    State & Images & Faster R-CNN & Mask R-CNN & Grounding DINO & Plain-DETR & DINOv3+DETR \\
    \midrule
    Assam & 37 & 0.80 & 0.78 & 0.82 & 0.78 & 0.83 \\
    Bihar & 49 & 0.83 & 0.84 & 0.92 & 0.79 & 0.82 \\
    Chhattisgarh & 47 & 0.70 & 0.75 & 0.77 & 0.37 & 0.49 \\
    Goa & 53 & 0.90 & 0.91 & 0.89 & 0.74 & 0.79 \\
    Gujarat & 39 & 0.92 & 0.87 & 0.78 & 0.63 & 0.59 \\
    Haryana & 42 & 0.82 & 0.86 & 0.68 & 0.63 & 0.67 \\
    Jharkhand & 49 & 0.63 & 0.65 & 0.63 & 0.69 & 0.80 \\
    Karnataka & 1144 & 0.54 & 0.55 & 0.60 & 0.54 & 0.56 \\
    Madhya Pradesh & 58 & 0.78 & 0.77 & 0.74 & 0.70 & 0.79 \\
    Maharashtra & 48 & 0.74 & 0.75 & 0.84 & 0.44 & 0.41 \\
    Odisha & 41 & 0.78 & 0.79 & 0.81 & 0.74 & 0.63 \\
    Punjab & 51 & 0.75 & 0.68 & 0.66 & 0.69 & 0.84 \\
    Rajasthan & 805 & 0.77 & 0.77 & 0.76 & 0.83 & 0.81 \\
    Tamil Nadu & 42 & 0.81 & 0.85 & 0.66 & 0.75 & 0.75 \\
    Uttar Pradesh & 105 & 0.78 & 0.83 & 0.86 & 0.73 & 0.77 \\
    Uttarakhand & 50 & 0.82 & 0.81 & 0.88 & 0.76 & 0.80 \\
    West Bengal & 33 & 0.81 & 0.72 & 0.91 & 0.85 & 0.91 \\
    \bottomrule
  \end{tabular}}
\end{table}

\section{Species: additional results}
\label{app:species_extras}

\begin{table*}[p]
\centering
\tiny
\setlength{\tabcolsep}{2pt}
\begin{sideways}\begin{minipage}{\textheight}\centering
\begin{tabular}{lrrr|cccccccc|cccccccc}
\toprule
& & & & \multicolumn{8}{c|}{Average precision} & \multicolumn{8}{c}{Top-1 recall} \\
Species & Pixels & Share & Chance & \makecell{GSV\\BioCLIP-2} & \makecell{S2\\TempCNN} & \makecell{S2 TempCNN\\GSV labels} & \makecell{S1\\TempCNN} & \makecell{PS\\TempCNN} & \makecell{S1+S2+PS\\TempCNN} & \makecell{SINR\\location} & \makecell{S1+S2+PS\\+ SINR} & \makecell{GSV\\BioCLIP-2} & \makecell{S2\\TempCNN} & \makecell{S2 TempCNN\\GSV labels} & \makecell{S1\\TempCNN} & \makecell{PS\\TempCNN} & \makecell{S1+S2+PS\\TempCNN} & \makecell{SINR\\location} & \makecell{S1+S2+PS\\+ SINR} \\
\midrule
\textit{Azadirachta indica}$^{\star}$ & 4,599 & 26.0\% & .260 & .791{\tiny$\pm$.003} & .515{\tiny$\pm$.003} & .450{\tiny$\pm$.005} & .369{\tiny$\pm$.002} & .552{\tiny$\pm$.005} & .527{\tiny$\pm$.014} & .390{\tiny$\pm$.012} & \textbf{.558{\tiny$\pm$.001}} & .798{\tiny$\pm$.008} & .622{\tiny$\pm$.024} & .682{\tiny$\pm$.008} & .590{\tiny$\pm$.016} & .644{\tiny$\pm$.013} & .664{\tiny$\pm$.010} & .600{\tiny$\pm$.059} & \textbf{.685{\tiny$\pm$.024}} \\
\textit{Vachellia nilotica}$^{\star}$ & 3,607 & 20.4\% & .204 & .774{\tiny$\pm$.003} & .391{\tiny$\pm$.004} & .382{\tiny$\pm$.007} & .286{\tiny$\pm$.006} & .387{\tiny$\pm$.012} & .397{\tiny$\pm$.001} & .283{\tiny$\pm$.012} & \textbf{.418{\tiny$\pm$.007}} & .760{\tiny$\pm$.013} & .491{\tiny$\pm$.025} & .501{\tiny$\pm$.005} & .389{\tiny$\pm$.021} & .458{\tiny$\pm$.005} & .435{\tiny$\pm$.019} & .298{\tiny$\pm$.030} & \textbf{.510{\tiny$\pm$.030}} \\
\textit{Cocos nucifera}$^{\star}$ & 1,562 & 8.8\% & .088 & .858{\tiny$\pm$.002} & .486{\tiny$\pm$.005} & .455{\tiny$\pm$.030} & .352{\tiny$\pm$.003} & .447{\tiny$\pm$.008} & .481{\tiny$\pm$.018} & .466{\tiny$\pm$.013} & \textbf{.504{\tiny$\pm$.007}} & .876{\tiny$\pm$.004} & .745{\tiny$\pm$.005} & .680{\tiny$\pm$.027} & .630{\tiny$\pm$.016} & .710{\tiny$\pm$.004} & .727{\tiny$\pm$.044} & .778{\tiny$\pm$.033} & \textbf{.779{\tiny$\pm$.007}} \\
\textit{Prosopis cineraria}$^{\star}$ & 1,269 & 7.2\% & .072 & .595{\tiny$\pm$.009} & .263{\tiny$\pm$.005} & .227{\tiny$\pm$.014} & .159{\tiny$\pm$.002} & .272{\tiny$\pm$.009} & .269{\tiny$\pm$.006} & .184{\tiny$\pm$.012} & \textbf{.285{\tiny$\pm$.005}} & .519{\tiny$\pm$.010} & .236{\tiny$\pm$.014} & .050{\tiny$\pm$.028} & .112{\tiny$\pm$.010} & .285{\tiny$\pm$.041} & \textbf{.287{\tiny$\pm$.046}} & .161{\tiny$\pm$.076} & .258{\tiny$\pm$.013} \\
\textit{Ailanthus excelsa}$^{\star}$ & 1,074 & 6.1\% & .061 & .712{\tiny$\pm$.004} & .218{\tiny$\pm$.005} & .216{\tiny$\pm$.024} & .144{\tiny$\pm$.004} & .220{\tiny$\pm$.004} & .221{\tiny$\pm$.006} & .192{\tiny$\pm$.011} & \textbf{.232{\tiny$\pm$.006}} & .637{\tiny$\pm$.004} & .224{\tiny$\pm$.031} & .109{\tiny$\pm$.039} & .074{\tiny$\pm$.022} & .237{\tiny$\pm$.031} & .256{\tiny$\pm$.016} & \textbf{.258{\tiny$\pm$.150}} & .167{\tiny$\pm$.013} \\
\textit{Pongamia pinnata} & 828 & 4.7\% & .047 & .472{\tiny$\pm$.016} & .223{\tiny$\pm$.020} & .153{\tiny$\pm$.026} & .173{\tiny$\pm$.001} & .204{\tiny$\pm$.011} & .199{\tiny$\pm$.002} & .163{\tiny$\pm$.019} & \textbf{.246{\tiny$\pm$.010}} & .541{\tiny$\pm$.011} & .251{\tiny$\pm$.029} & .079{\tiny$\pm$.046} & .228{\tiny$\pm$.050} & .243{\tiny$\pm$.016} & \textbf{.272{\tiny$\pm$.020}} & .161{\tiny$\pm$.026} & .257{\tiny$\pm$.005} \\
\textit{Prosopis juliflora} & 603 & 3.4\% & .034 & .644{\tiny$\pm$.010} & .208{\tiny$\pm$.015} & .189{\tiny$\pm$.003} & .092{\tiny$\pm$.001} & .200{\tiny$\pm$.012} & .228{\tiny$\pm$.026} & .114{\tiny$\pm$.007} & \textbf{.230{\tiny$\pm$.003}} & .571{\tiny$\pm$.013} & .092{\tiny$\pm$.029} & .034{\tiny$\pm$.019} & .006{\tiny$\pm$.005} & \textbf{.114{\tiny$\pm$.027}} & .104{\tiny$\pm$.047} & .009{\tiny$\pm$.012} & .030{\tiny$\pm$.014} \\
\textit{Dalbergia sissoo} & 427 & 2.4\% & .024 & .353{\tiny$\pm$.002} & .064{\tiny$\pm$.002} & .045{\tiny$\pm$.001} & .045{\tiny$\pm$.003} & .072{\tiny$\pm$.002} & .061{\tiny$\pm$.007} & .060{\tiny$\pm$.003} & \textbf{.078{\tiny$\pm$.003}} & .370{\tiny$\pm$.012} & .002{\tiny$\pm$.003} & .002{\tiny$\pm$.001} & .001{\tiny$\pm$.001} & \textbf{.009{\tiny$\pm$.010}} & .002{\tiny$\pm$.000} & .000{\tiny$\pm$.000} & .001{\tiny$\pm$.001} \\
\textit{Mangifera indica} & 294 & 1.7\% & .017 & .275{\tiny$\pm$.007} & .045{\tiny$\pm$.002} & .038{\tiny$\pm$.004} & .030{\tiny$\pm$.000} & .032{\tiny$\pm$.005} & .043{\tiny$\pm$.004} & .030{\tiny$\pm$.003} & \textbf{.046{\tiny$\pm$.007}} & .221{\tiny$\pm$.000} & \textbf{.007{\tiny$\pm$.007}} & .000{\tiny$\pm$.000} & .000{\tiny$\pm$.000} & .006{\tiny$\pm$.004} & .003{\tiny$\pm$.000} & .002{\tiny$\pm$.002} & .003{\tiny$\pm$.006} \\
\textit{Tamarindus indica} & 292 & 1.7\% & .017 & .263{\tiny$\pm$.022} & \textbf{.168{\tiny$\pm$.014}} & .039{\tiny$\pm$.012} & .100{\tiny$\pm$.005} & .148{\tiny$\pm$.024} & .155{\tiny$\pm$.012} & .126{\tiny$\pm$.026} & .165{\tiny$\pm$.008} & .126{\tiny$\pm$.015} & \textbf{.219{\tiny$\pm$.037}} & .000{\tiny$\pm$.000} & .038{\tiny$\pm$.024} & .123{\tiny$\pm$.036} & .174{\tiny$\pm$.050} & .094{\tiny$\pm$.100} & .171{\tiny$\pm$.009} \\
\textit{Ficus religiosa} & 284 & 1.6\% & .016 & .369{\tiny$\pm$.014} & .059{\tiny$\pm$.003} & .044{\tiny$\pm$.005} & .030{\tiny$\pm$.001} & .054{\tiny$\pm$.006} & .051{\tiny$\pm$.006} & .041{\tiny$\pm$.002} & \textbf{.064{\tiny$\pm$.003}} & .445{\tiny$\pm$.013} & \textbf{.014{\tiny$\pm$.007}} & .001{\tiny$\pm$.002} & .000{\tiny$\pm$.000} & .013{\tiny$\pm$.004} & .007{\tiny$\pm$.007} & .000{\tiny$\pm$.000} & .008{\tiny$\pm$.005} \\
\textit{Morus alba} & 270 & 1.5\% & .015 & .424{\tiny$\pm$.013} & .063{\tiny$\pm$.006} & .042{\tiny$\pm$.004} & .039{\tiny$\pm$.003} & .069{\tiny$\pm$.002} & .068{\tiny$\pm$.006} & .034{\tiny$\pm$.002} & \textbf{.084{\tiny$\pm$.010}} & .377{\tiny$\pm$.025} & .001{\tiny$\pm$.002} & .000{\tiny$\pm$.000} & .000{\tiny$\pm$.000} & \textbf{.027{\tiny$\pm$.006}} & .004{\tiny$\pm$.000} & .000{\tiny$\pm$.000} & .000{\tiny$\pm$.000} \\
\textit{Eucalyptus tereticornis} & 182 & 1.0\% & .010 & .541{\tiny$\pm$.002} & .014{\tiny$\pm$.000} & .013{\tiny$\pm$.001} & .013{\tiny$\pm$.002} & .016{\tiny$\pm$.003} & .017{\tiny$\pm$.001} & \textbf{.021{\tiny$\pm$.006}} & .016{\tiny$\pm$.001} & .469{\tiny$\pm$.022} & .000{\tiny$\pm$.000} & .000{\tiny$\pm$.000} & \textbf{.002{\tiny$\pm$.003}} & .000{\tiny$\pm$.000} & .000{\tiny$\pm$.000} & .000{\tiny$\pm$.000} & .000{\tiny$\pm$.000} \\
\textit{Ficus benghalensis} & 179 & 1.0\% & .010 & .322{\tiny$\pm$.012} & .053{\tiny$\pm$.008} & .055{\tiny$\pm$.004} & .028{\tiny$\pm$.004} & .086{\tiny$\pm$.014} & .052{\tiny$\pm$.011} & .016{\tiny$\pm$.002} & \textbf{.094{\tiny$\pm$.014}} & .227{\tiny$\pm$.012} & .004{\tiny$\pm$.006} & .002{\tiny$\pm$.003} & .000{\tiny$\pm$.000} & \textbf{.030{\tiny$\pm$.014}} & .006{\tiny$\pm$.010} & .000{\tiny$\pm$.000} & .000{\tiny$\pm$.000} \\
\textit{Tectona grandis} & 169 & 1.0\% & .010 & .281{\tiny$\pm$.011} & .049{\tiny$\pm$.003} & .024{\tiny$\pm$.001} & .034{\tiny$\pm$.003} & .039{\tiny$\pm$.001} & .045{\tiny$\pm$.006} & .043{\tiny$\pm$.004} & \textbf{.053{\tiny$\pm$.002}} & .294{\tiny$\pm$.017} & \textbf{.006{\tiny$\pm$.006}} & .000{\tiny$\pm$.000} & .000{\tiny$\pm$.000} & .000{\tiny$\pm$.000} & .002{\tiny$\pm$.003} & .000{\tiny$\pm$.000} & .000{\tiny$\pm$.000} \\
\textit{Areca catechu} & 143 & 0.8\% & .008 & .356{\tiny$\pm$.016} & .172{\tiny$\pm$.005} & .022{\tiny$\pm$.012} & .045{\tiny$\pm$.006} & .183{\tiny$\pm$.024} & \textbf{.225{\tiny$\pm$.011}} & .117{\tiny$\pm$.009} & .215{\tiny$\pm$.021} & .110{\tiny$\pm$.011} & .110{\tiny$\pm$.045} & .000{\tiny$\pm$.000} & .005{\tiny$\pm$.008} & .117{\tiny$\pm$.074} & .126{\tiny$\pm$.042} & \textbf{.217{\tiny$\pm$.164}} & .086{\tiny$\pm$.077} \\
\textit{Aegle marmelos} & 129 & 0.7\% & .007 & .066{\tiny$\pm$.005} & .017{\tiny$\pm$.000} & .008{\tiny$\pm$.002} & .015{\tiny$\pm$.002} & \textbf{.024{\tiny$\pm$.002}} & .022{\tiny$\pm$.004} & .015{\tiny$\pm$.003} & .022{\tiny$\pm$.003} & .005{\tiny$\pm$.009} & \textbf{.000{\tiny$\pm$.000}} & .000{\tiny$\pm$.000} & .000{\tiny$\pm$.000} & .000{\tiny$\pm$.000} & .000{\tiny$\pm$.000} & .000{\tiny$\pm$.000} & .000{\tiny$\pm$.000} \\
\textit{Ziziphus jujuba} & 113 & 0.6\% & .006 & .078{\tiny$\pm$.005} & .009{\tiny$\pm$.001} & .007{\tiny$\pm$.000} & .009{\tiny$\pm$.001} & .010{\tiny$\pm$.001} & .009{\tiny$\pm$.001} & .008{\tiny$\pm$.001} & \textbf{.011{\tiny$\pm$.003}} & .000{\tiny$\pm$.000} & \textbf{.000{\tiny$\pm$.000}} & .000{\tiny$\pm$.000} & .000{\tiny$\pm$.000} & .000{\tiny$\pm$.000} & .000{\tiny$\pm$.000} & .000{\tiny$\pm$.000} & .000{\tiny$\pm$.000} \\
\textit{Samanea saman} & 99 & 0.6\% & .006 & .227{\tiny$\pm$.024} & .030{\tiny$\pm$.008} & .012{\tiny$\pm$.006} & .021{\tiny$\pm$.004} & .027{\tiny$\pm$.001} & \textbf{.032{\tiny$\pm$.005}} & .029{\tiny$\pm$.005} & .031{\tiny$\pm$.004} & .091{\tiny$\pm$.027} & .000{\tiny$\pm$.000} & .000{\tiny$\pm$.000} & .000{\tiny$\pm$.000} & \textbf{.007{\tiny$\pm$.006}} & .000{\tiny$\pm$.000} & .000{\tiny$\pm$.000} & .000{\tiny$\pm$.000} \\
\bottomrule
\end{tabular}
\caption{Per-species results (10\,km blocked cross-validation, out-of-fold, all 17{,}671 pixels; mean{\tiny$\pm$SD} over 3 model seeds). Species sorted by labelled pixels; $^{\star}$ the five most common. Chance = prevalence, the chance level of both AP and top-1 recall. Top-1 recall: share of the species' pixels for which it is the highest-scoring species. Bold: best non-GSV model per species within each group. S2 TempCNN, GSV labels: trained on cross-fitted street-view predictions.}
\label{tab:per-species}
\end{minipage}\end{sideways}
\end{table*}

\begin{table*}[p]
\centering
\tiny
\setlength{\tabcolsep}{1.5pt}
\begin{sideways}\begin{minipage}{\textheight}\centering
\begin{tabular}{lccccccccccccccccccc}
\toprule
Model & \rotatebox{90}{Neem} & \rotatebox{90}{Babul} & \rotatebox{90}{Coconut} & \rotatebox{90}{Khejri} & \rotatebox{90}{Ailanthus} & \rotatebox{90}{Pongamia} & \rotatebox{90}{Mesquite} & \rotatebox{90}{Shisham} & \rotatebox{90}{Mango} & \rotatebox{90}{Tamarind} & \rotatebox{90}{Sacred fig} & \rotatebox{90}{White mulberry} & \rotatebox{90}{Forest red gum} & \rotatebox{90}{Banyan} & \rotatebox{90}{Teak} & \rotatebox{90}{Areca palm} & \rotatebox{90}{Bael} & \rotatebox{90}{Indian jujube} & \rotatebox{90}{Rain tree} \\
\midrule
Street view (GSV): BioCLIP-2 ViT-L/14 + LoRA & .79 & .77 & .86 & .60 & .71 & .47 & .64 & .35 & .28 & .26 & .37 & .42 & .54 & .32 & .28 & .36 & .07 & .08 & .23 \\
Street view (GSV): CLIP ViT-L/14 + LoRA & .77 & .75 & .85 & .51 & .61 & .35 & .59 & .23 & .10 & .08 & .23 & .29 & .47 & .17 & .08 & .14 & .02 & .09 & .03 \\
Street view (GSV): ViT-B/16 (ImageNet) + LoRA & .60 & .65 & .75 & .30 & .40 & .31 & .54 & .13 & .13 & .11 & .19 & .26 & .20 & .18 & .08 & .27 & .06 & .11 & .04 \\
Street view (GSV): ResNet-50 (ImageNet) & .66 & .68 & .80 & .39 & .52 & .29 & .55 & .14 & .06 & .11 & .21 & .25 & .22 & .15 & .05 & .23 & .03 & .05 & .06 \\
SkySat RGB: BioCLIP-2 ViT-L/14 + LoRA & .38 & .30 & .26 & .14 & .11 & .10 & .06 & .03 & .02 & .05 & .01 & .02 & .01 & .01 & .01 & .03 & .01 & .01 & .02 \\
SkySat RGB: CLIP ViT-L/14 + LoRA & .39 & .30 & .27 & .15 & .11 & .10 & .05 & .04 & .02 & .04 & .01 & .03 & .01 & .01 & .02 & .03 & .01 & .01 & .02 \\
SkySat RGB: ViT-B/16 (ImageNet) + LoRA & .39 & .30 & .27 & .14 & .11 & .10 & .08 & .04 & .02 & .05 & .02 & .03 & .01 & .01 & .02 & .03 & .02 & .01 & .02 \\
SkySat RGB: ResNet-50 (ImageNet) & .36 & .25 & .26 & .14 & .12 & .10 & .06 & .03 & .02 & .05 & .02 & .03 & .01 & .01 & .02 & .04 & .01 & .01 & .02 \\
Sentinel-2: TempCNN & .52 & .39 & .49 & .26 & .22 & .22 & .21 & .06 & .05 & .17 & .06 & .06 & .01 & .05 & .05 & .17 & .02 & .01 & .03 \\
Sentinel-2: TempCNN, GSV-model labels & .45 & .38 & .45 & .23 & .22 & .15 & .19 & .05 & .04 & .04 & .04 & .04 & .01 & .05 & .02 & .02 & .01 & .01 & .01 \\
Sentinel-2: TempCNN, zero-shot BioCLIP-2 labels & .37 & .32 & .46 & .16 & .14 & .05 & .14 & .03 & .02 & .01 & .03 & .03 & .01 & .02 & .02 & .05 & .01 & .01 & .01 \\
Sentinel-2: MLP & .48 & .37 & .44 & .23 & .20 & .18 & .18 & .05 & .03 & .10 & .04 & .06 & .01 & .04 & .06 & .12 & .02 & .01 & .03 \\
Sentinel-2: XGBoost & .42 & .35 & .42 & .22 & .19 & .15 & .14 & .04 & .02 & .11 & .03 & .04 & .01 & .03 & .03 & .08 & .01 & .01 & .02 \\
Sentinel-1: TempCNN & .37 & .29 & .35 & .16 & .14 & .17 & .09 & .04 & .03 & .10 & .03 & .04 & .01 & .03 & .03 & .04 & .01 & .01 & .02 \\
Sentinel-1: MLP & .36 & .30 & .33 & .17 & .14 & .18 & .09 & .04 & .03 & .08 & .02 & .04 & .01 & .02 & .04 & .04 & .02 & .01 & .02 \\
Sentinel-1: XGBoost & .35 & .29 & .29 & .15 & .15 & .14 & .08 & .04 & .02 & .09 & .02 & .03 & .01 & .02 & .03 & .06 & .01 & .01 & .02 \\
PlanetScope: TempCNN & .55 & .39 & .45 & .27 & .22 & .20 & .20 & .07 & .03 & .15 & .05 & .07 & .02 & .09 & .04 & .18 & .02 & .01 & .03 \\
PlanetScope: MLP & .48 & .34 & .44 & .24 & .19 & .16 & .12 & .05 & .03 & .10 & .04 & .04 & .01 & .02 & .04 & .11 & .02 & .01 & .03 \\
PlanetScope: XGBoost & .46 & .35 & .44 & .21 & .17 & .15 & .13 & .04 & .03 & .09 & .03 & .05 & .02 & .02 & .02 & .08 & .03 & .01 & .02 \\
S1 + S2: TempCNN & .51 & .40 & .48 & .25 & .23 & .20 & .22 & .06 & .04 & .16 & .05 & .06 & .01 & .07 & .06 & .16 & .02 & .01 & .03 \\
S1 + S2: MLP & .48 & .38 & .45 & .23 & .20 & .17 & .19 & .06 & .03 & .12 & .05 & .05 & .02 & .06 & .05 & .12 & .02 & .01 & .02 \\
S1 + S2: XGBoost & .43 & .36 & .43 & .23 & .18 & .15 & .14 & .04 & .03 & .10 & .02 & .06 & .02 & .03 & .03 & .07 & .01 & .01 & .02 \\
S1 + S2 + PS: TempCNN & .53 & .40 & .48 & .27 & .22 & .20 & .23 & .06 & .04 & .15 & .05 & .07 & .02 & .05 & .05 & .22 & .02 & .01 & .03 \\
S1 + S2 + PS: MLP & .51 & .37 & .45 & .24 & .19 & .18 & .18 & .06 & .03 & .11 & .04 & .05 & .02 & .04 & .04 & .13 & .02 & .01 & .03 \\
S1 + S2 + PS: XGBoost & .45 & .37 & .46 & .23 & .19 & .15 & .14 & .04 & .02 & .10 & .03 & .04 & .01 & .03 & .03 & .11 & .02 & .01 & .02 \\
AlphaEarth: MLP & .50 & .35 & .56 & .25 & .20 & .19 & .15 & .06 & .04 & .15 & .04 & .06 & .02 & .02 & .04 & .19 & .02 & .01 & .02 \\
AlphaEarth: XGBoost & .47 & .35 & .51 & .24 & .20 & .19 & .13 & .06 & .03 & .10 & .03 & .04 & .01 & .02 & .03 & .12 & .02 & .01 & .02 \\
Presto: MLP & .48 & .41 & .45 & .23 & .22 & .17 & .15 & .05 & .03 & .07 & .03 & .06 & .02 & .05 & .04 & .06 & .03 & .01 & .03 \\
Presto: XGBoost & .47 & .37 & .39 & .22 & .19 & .17 & .14 & .05 & .03 & .08 & .03 & .05 & .01 & .04 & .03 & .06 & .02 & .01 & .01 \\
Tessera: MLP & .46 & .36 & .51 & .21 & .19 & .20 & .13 & .06 & .04 & .15 & .05 & .05 & .02 & .05 & .03 & .27 & .02 & .01 & .02 \\
Tessera: XGBoost & .42 & .34 & .44 & .19 & .17 & .20 & .10 & .05 & .03 & .10 & .03 & .04 & .02 & .03 & .03 & .13 & .02 & .01 & .01 \\
Location: SINR & .39 & .28 & .47 & .18 & .19 & .16 & .11 & .06 & .03 & .13 & .04 & .03 & .02 & .02 & .04 & .12 & .01 & .01 & .03 \\
Location: Coordinate network & .43 & .25 & .47 & .21 & .17 & .15 & .09 & .06 & .03 & .13 & .04 & .03 & .01 & .02 & .03 & .06 & .01 & .01 & .03 \\
Sentinel-2 + location: S2 TempCNN + SINR (late fusion) & .52 & .39 & .51 & .27 & .23 & .23 & .21 & .07 & .04 & .17 & .06 & .07 & .02 & .06 & .05 & .18 & .02 & .01 & .03 \\
Sentinel-1 + Sentinel-2 + PlanetScope + location: TempCNN per sensor + SINR (late fusion) & .56 & .42 & .50 & .28 & .23 & .25 & .23 & .08 & .05 & .16 & .06 & .08 & .02 & .09 & .05 & .22 & .02 & .01 & .03 \\
All inputs + location: One model per input + SINR (late fusion) & .81 & .77 & .84 & .61 & .73 & .49 & .69 & .39 & .26 & .32 & .36 & .39 & .52 & .35 & .29 & .49 & .06 & .07 & .21 \\
\bottomrule
\end{tabular}
\caption{Per-species AP of every Table~\ref{tab:main} model (mean over 3 model seeds; SDs in the released CSV). Species sorted by labelled pixels.}
\label{tab:app-per-species-ap}
\end{minipage}\end{sideways}
\end{table*}

\begin{table*}[p]
\centering
\tiny
\setlength{\tabcolsep}{1.5pt}
\begin{sideways}\begin{minipage}{\textheight}\centering
\begin{tabular}{lccccccccccccccccccc}
\toprule
Model & \rotatebox{90}{Neem} & \rotatebox{90}{Babul} & \rotatebox{90}{Coconut} & \rotatebox{90}{Khejri} & \rotatebox{90}{Ailanthus} & \rotatebox{90}{Pongamia} & \rotatebox{90}{Mesquite} & \rotatebox{90}{Shisham} & \rotatebox{90}{Mango} & \rotatebox{90}{Tamarind} & \rotatebox{90}{Sacred fig} & \rotatebox{90}{White mulberry} & \rotatebox{90}{Forest red gum} & \rotatebox{90}{Banyan} & \rotatebox{90}{Teak} & \rotatebox{90}{Areca palm} & \rotatebox{90}{Bael} & \rotatebox{90}{Indian jujube} & \rotatebox{90}{Rain tree} \\
\midrule
Street view (GSV): BioCLIP-2 ViT-L/14 + LoRA & .90 & .91 & .98 & .92 & .95 & .92 & .97 & .93 & .87 & .89 & .94 & .95 & .94 & .93 & .93 & .95 & .86 & .87 & .93 \\
Street view (GSV): CLIP ViT-L/14 + LoRA & .89 & .90 & .98 & .90 & .93 & .90 & .96 & .90 & .80 & .81 & .91 & .92 & .94 & .91 & .87 & .94 & .80 & .87 & .82 \\
Street view (GSV): ViT-B/16 (ImageNet) + LoRA & .80 & .86 & .95 & .83 & .86 & .87 & .95 & .84 & .81 & .82 & .87 & .90 & .86 & .87 & .87 & .92 & .84 & .83 & .84 \\
Street view (GSV): ResNet-50 (ImageNet) & .84 & .88 & .96 & .86 & .89 & .87 & .95 & .84 & .76 & .84 & .87 & .89 & .89 & .86 & .85 & .89 & .81 & .82 & .83 \\
SkySat RGB: BioCLIP-2 ViT-L/14 + LoRA & .66 & .61 & .81 & .67 & .68 & .72 & .66 & .61 & .59 & .78 & .45 & .64 & .49 & .54 & .63 & .81 & .60 & .48 & .79 \\
SkySat RGB: CLIP ViT-L/14 + LoRA & .67 & .60 & .81 & .68 & .68 & .73 & .65 & .63 & .58 & .77 & .46 & .67 & .53 & .52 & .63 & .80 & .63 & .53 & .78 \\
SkySat RGB: ViT-B/16 (ImageNet) + LoRA & .67 & .61 & .81 & .67 & .66 & .74 & .70 & .64 & .55 & .79 & .52 & .66 & .45 & .59 & .66 & .79 & .65 & .53 & .76 \\
SkySat RGB: ResNet-50 (ImageNet) & .65 & .57 & .79 & .67 & .68 & .73 & .65 & .57 & .55 & .78 & .48 & .65 & .49 & .54 & .65 & .81 & .57 & .47 & .75 \\
Sentinel-2: TempCNN & .75 & .72 & .92 & .83 & .85 & .86 & .84 & .76 & .68 & .91 & .72 & .79 & .62 & .70 & .84 & .92 & .74 & .57 & .87 \\
Sentinel-2: TempCNN, GSV-model labels & .70 & .70 & .91 & .80 & .82 & .81 & .80 & .67 & .62 & .65 & .70 & .75 & .57 & .70 & .75 & .56 & .51 & .49 & .58 \\
Sentinel-2: TempCNN, zero-shot BioCLIP-2 labels & .62 & .67 & .91 & .71 & .73 & .47 & .74 & .58 & .58 & .44 & .62 & .72 & .60 & .63 & .64 & .83 & .68 & .52 & .75 \\
Sentinel-2: MLP & .73 & .71 & .92 & .81 & .83 & .84 & .80 & .71 & .66 & .88 & .66 & .78 & .60 & .64 & .82 & .90 & .72 & .55 & .86 \\
Sentinel-2: XGBoost & .69 & .67 & .89 & .79 & .82 & .77 & .78 & .64 & .58 & .77 & .58 & .69 & .56 & .62 & .71 & .76 & .61 & .53 & .75 \\
Sentinel-1: TempCNN & .66 & .64 & .89 & .74 & .77 & .84 & .74 & .70 & .65 & .86 & .65 & .76 & .56 & .71 & .84 & .90 & .66 & .54 & .84 \\
Sentinel-1: MLP & .65 & .64 & .87 & .75 & .77 & .84 & .75 & .67 & .62 & .83 & .62 & .74 & .49 & .70 & .82 & .89 & .70 & .56 & .78 \\
Sentinel-1: XGBoost & .64 & .63 & .80 & .73 & .77 & .77 & .70 & .64 & .50 & .80 & .57 & .69 & .48 & .62 & .72 & .82 & .51 & .54 & .68 \\
PlanetScope: TempCNN & .76 & .72 & .91 & .84 & .84 & .85 & .83 & .77 & .65 & .90 & .71 & .81 & .63 & .72 & .86 & .93 & .78 & .57 & .85 \\
PlanetScope: MLP & .73 & .69 & .91 & .83 & .83 & .83 & .77 & .73 & .61 & .87 & .69 & .77 & .61 & .64 & .80 & .91 & .73 & .55 & .85 \\
PlanetScope: XGBoost & .71 & .68 & .90 & .80 & .79 & .77 & .77 & .67 & .61 & .78 & .61 & .72 & .59 & .62 & .65 & .74 & .66 & .53 & .72 \\
S1 + S2: TempCNN & .74 & .72 & .92 & .83 & .85 & .86 & .84 & .75 & .68 & .91 & .74 & .80 & .61 & .72 & .85 & .92 & .73 & .58 & .88 \\
S1 + S2: MLP & .73 & .71 & .91 & .81 & .84 & .84 & .81 & .73 & .65 & .89 & .69 & .79 & .60 & .69 & .80 & .90 & .74 & .55 & .84 \\
S1 + S2: XGBoost & .70 & .68 & .88 & .81 & .81 & .79 & .75 & .67 & .59 & .75 & .57 & .73 & .57 & .65 & .64 & .83 & .64 & .54 & .70 \\
S1 + S2 + PS: TempCNN & .75 & .73 & .92 & .84 & .85 & .86 & .85 & .75 & .68 & .91 & .72 & .81 & .65 & .71 & .86 & .95 & .77 & .59 & .88 \\
S1 + S2 + PS: MLP & .74 & .71 & .91 & .82 & .83 & .84 & .81 & .74 & .62 & .87 & .69 & .80 & .59 & .68 & .80 & .91 & .70 & .55 & .81 \\
S1 + S2 + PS: XGBoost & .72 & .68 & .90 & .82 & .81 & .74 & .76 & .64 & .59 & .80 & .58 & .72 & .57 & .60 & .64 & .77 & .66 & .55 & .74 \\
AlphaEarth: MLP & .75 & .70 & .94 & .83 & .85 & .86 & .83 & .76 & .71 & .92 & .70 & .83 & .68 & .67 & .86 & .95 & .78 & .60 & .87 \\
AlphaEarth: XGBoost & .73 & .69 & .92 & .82 & .83 & .82 & .78 & .72 & .62 & .84 & .66 & .76 & .59 & .58 & .73 & .88 & .66 & .51 & .77 \\
Presto: MLP & .73 & .73 & .92 & .82 & .85 & .85 & .82 & .74 & .68 & .87 & .68 & .81 & .70 & .68 & .84 & .90 & .76 & .61 & .86 \\
Presto: XGBoost & .73 & .69 & .90 & .80 & .81 & .81 & .79 & .72 & .60 & .79 & .62 & .76 & .58 & .61 & .75 & .82 & .66 & .58 & .70 \\
Tessera: MLP & .72 & .70 & .93 & .81 & .82 & .86 & .78 & .73 & .66 & .90 & .73 & .80 & .63 & .70 & .81 & .95 & .76 & .60 & .83 \\
Tessera: XGBoost & .70 & .67 & .89 & .78 & .78 & .83 & .72 & .68 & .61 & .83 & .62 & .73 & .60 & .62 & .76 & .86 & .70 & .56 & .71 \\
Location: SINR & .70 & .64 & .92 & .80 & .84 & .83 & .81 & .75 & .63 & .90 & .66 & .75 & .66 & .63 & .86 & .93 & .67 & .57 & .87 \\
Location: Coordinate network & .72 & .60 & .92 & .81 & .83 & .83 & .78 & .74 & .60 & .91 & .68 & .76 & .61 & .61 & .85 & .89 & .69 & .57 & .87 \\
Sentinel-2 + location: S2 TempCNN + SINR (late fusion) & .75 & .72 & .93 & .84 & .86 & .86 & .86 & .77 & .69 & .92 & .73 & .80 & .64 & .71 & .86 & .93 & .74 & .58 & .88 \\
Sentinel-1 + Sentinel-2 + PlanetScope + location: TempCNN per sensor + SINR (late fusion) & .77 & .74 & .92 & .85 & .86 & .87 & .86 & .79 & .70 & .91 & .74 & .83 & .64 & .74 & .87 & .95 & .78 & .59 & .88 \\
All inputs + location: One model per input + SINR (late fusion) & .91 & .91 & .98 & .93 & .96 & .93 & .97 & .94 & .87 & .94 & .95 & .95 & .95 & .93 & .94 & .96 & .85 & .85 & .94 \\
\bottomrule
\end{tabular}
\caption{Per-species AUROC of every Table~\ref{tab:main} model (mean over 3 model seeds; SDs in the released CSV). Species sorted by labelled pixels.}
\label{tab:app-per-species-auroc}
\end{minipage}\end{sideways}
\end{table*}

\begin{figure}[t]
  \centering
  \includegraphics[width=\linewidth]{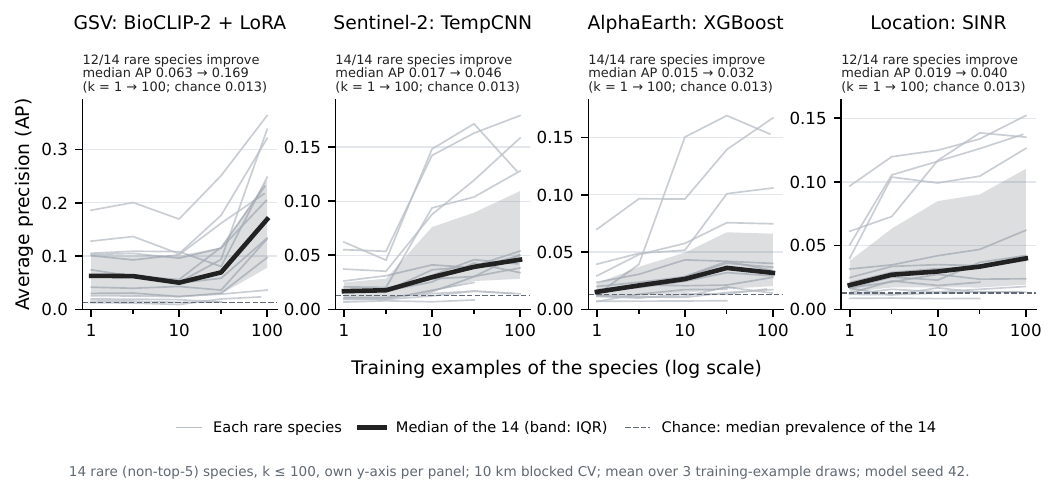}
  \caption{\textbf{Few-shot accuracy for the 14 species outside the five most common.}
  Gray lines show each species; the black line and band show the median and interquartile
  range; the dashed line shows chance (median prevalence of the 14 species). Each panel has
  its own y-axis. Training examples per species on a log scale, $k \le 100$; 10\,km blocked
  cross-validation; mean over three draws of the training examples; model seed 42.}
  \label{fig:app-fewshot-rare}
\end{figure}

\begin{figure}[t]
  \centering
  \includegraphics[width=\linewidth]{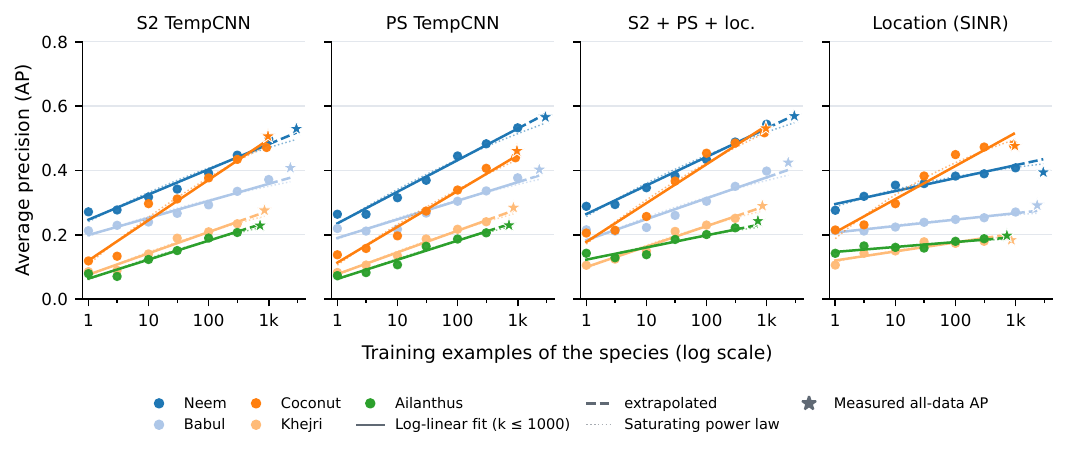}
  \caption{\textbf{Per-species scaling fits.} Few-shot AP for the five most common species
  (points), log-linear fits on $k \le 1000$ (solid, dashed where extrapolated to the all-data
  training size) and saturating power-law fits (dotted). Stars mark the measured all-data AP,
  which the fits do not use.}
  \label{fig:app-scaling-fits}
\end{figure}

\begin{table}[t]
\centering
\scriptsize
\begin{tabular}{lrrrr}
\toprule
Ranking & $K$ & Precision@$K$ & Annotations per 100 trees & Enrichment \\
\midrule
GSV BioCLIP+LoRA & 25 & 0.434 & 230 & 37.5 \\
 & 50 & 0.319 & 313 & 27.0 \\
 & 100 & 0.222 & 451 & 18.4 \\
 & 200 & 0.140 & 713 & 11.5 \\
\midrule
GSV + S2 TempCNN + SINR (late fusion) & 25 & 0.450 & 222 & 38.8 \\
 & 50 & 0.336 & 298 & 28.6 \\
 & 100 & 0.232 & 430 & 19.3 \\
 & 200 & 0.146 & 685 & 12.0 \\
\midrule
Two-stage: S2+SINR top 500 -> GSV rerank & 25 & 0.365 & 274 & 31.8 \\
 & 50 & 0.253 & 396 & 21.4 \\
 & 100 & 0.162 & 617 & 13.5 \\
 & 200 & 0.095 & 1{,}051 & 7.9 \\
\midrule
Two-stage: S2+SINR top 200 -> GSV rerank & 25 & 0.309 & 324 & 26.7 \\
 & 50 & 0.197 & 508 & 16.7 \\
 & 100 & 0.117 & 856 & 9.8 \\
 & 200 & 0.063 & 1{,}592 & 5.2 \\
\midrule
S2 TempCNN + SINR (late fusion) & 25 & 0.113 & 882 & 9.8 \\
 & 50 & 0.091 & 1{,}099 & 7.7 \\
 & 100 & 0.077 & 1{,}299 & 6.4 \\
 & 200 & 0.063 & 1{,}592 & 5.2 \\
\midrule
S2 TempCNN & 25 & 0.111 & 904 & 9.7 \\
 & 50 & 0.089 & 1{,}119 & 7.5 \\
 & 100 & 0.073 & 1{,}370 & 5.9 \\
 & 200 & 0.061 & 1{,}637 & 5.1 \\
\midrule
SINR & 25 & 0.052 & 1{,}923 & 4.5 \\
 & 50 & 0.056 & 1{,}796 & 4.9 \\
 & 100 & 0.056 & 1{,}770 & 4.5 \\
 & 200 & 0.050 & 2{,}003 & 4.2 \\
\bottomrule
\end{tabular}
\caption{Supersampling simulation for the 12 rare species: precision of the top $K$ candidates per species, annotations needed per 100 trees (random: 8{,}216), and enrichment over random.}
\label{tab:app-supersampling}
\end{table}

\clearpage
\section{Model and preprocessing details}
\label{app:methods}

\begin{table}[H]
  \centering
  \caption{Model details. All models are trained on the inner training
  blocks of each outer fold and selected on its inner validation blocks.
  MLP and XGBoost models are trained per species; all other models predict
  all 19 species jointly.}
  \label{tab:app-models}
  \scriptsize
  \setlength{\tabcolsep}{2.5pt}
  \begin{tabular}{>{\raggedright\arraybackslash}p{1.65cm}>{\raggedright\arraybackslash}p{1.75cm}>{\raggedright\arraybackslash}p{2.75cm}>{\raggedright\arraybackslash}p{1.2cm}>{\raggedright\arraybackslash}p{1.95cm}c>{\raggedright\arraybackslash}p{1.15cm}>{\raggedright\arraybackslash}p{1.2cm}}
    \toprule
    Model & Inputs & Architecture & Loss & Optimizer / schedule & Batch & Epochs / stopping & Selection \\
    \midrule
    BioCLIP-2 ViT-L/14 + LoRA & GSV image or SkySat crop, 224\,px & LoRA $r{=}2$, $\alpha{=}1$, dropout 0.25 on q, k, v; text-embedding head $\times$100 + bias & BCE (19) & AdamW $2{\times}10^{-4}$, wd $10^{-2}$, cosine, fp16 & 32 & 10 & inner-val macro AP \\
    CLIP ViT-L/14 + LoRA & same & as above, OpenAI weights & BCE (19) & as above & 32 & 10 & inner-val macro AP \\
    ViT-B/16 + LoRA & same, ImageNet normalization & LoRA $r{=}2$ on q, k, v; Linear(768, 19), bias = logit prior & BCE (19) & AdamW $2{\times}10^{-4}$, wd $10^{-2}$, cosine & 32 & 10 & inner-val macro AP \\
    ResNet-50 & same, Resize 256 + RandomCrop 224 & full fine-tune; Dropout 0.5 + Linear(2048, 19) & BCE (19) & AdamW $10^{-3}$, wd $10^{-4}$, ReduceLROnPlateau & 32 & $\le$20, patience 5 & inner-val macro AP \\
    TempCNN & 48 bins $\times$ channels (S2 12, S1 4, PS 6), standardized & 3 $\times$ [Conv1d k5, 64, BN, ReLU, dropout 0.2] $\to$ FC 256 $\to$ 19 & BCE (19), no class weights & AdamW $10^{-3}$, wd $10^{-4}$ & 128 & $\le$100, patience 15 & inner-val macro AP \\
    MLP (per species) & flattened series or embedding, standardized & 512--256--128 (BN, ReLU, dropout 0.5) $\to$ 1 & BCE, positive weighting if prevalence $<$ 0.4 & AdamW $10^{-4}$, wd $10^{-4}$, ReduceLROnPlateau & 32 & $\le$50, patience 15 & inner-val AP \\
    XGBoost (per species) & flattened series or embedding & 500 trees, depth 6, learning rate 0.05, subsample 0.8, column sample 0.8 & logloss & -- & -- & early stop 30 rounds & inner-val AUPRC \\
    SINR & latitude, longitude & 12 levels, width 256, 4 residual blocks, dropout 0.1 & BCE (19) & AdamW $10^{-3}$, wd $10^{-4}$, gradient clip 5 & 512 & 20 & inner-val macro AP \\
    Coordinate network & lat, lon, lat$+$lon, lat$-$lon (standardized) & 4 $\to$ 128 $\to$ 128 $\to$ 19 & BCE (19) & AdamW $10^{-3}$, wd $10^{-4}$ & 128 & $\le$100, patience 15 & inner-val macro AP \\
    Late fusion & per-source logits & convex weights on a simplex grid (step 0.05 for $\le$3 sources, 0.1 for $\ge$4) & -- & -- & -- & -- & inner-val macro AP per fold \\
    \bottomrule
  \end{tabular}
\end{table}

\paragraph{Preprocessing.} Sentinel-2: \texttt{COPERNICUS/S2\_SR\_HARMONIZED},
2022--2023; observations with Cloud Score+ \texttt{cs\_cdf} $\ge$ 0.6;
bands B2--B8, B8A, B11 and B12 plus NDVI and an observation mask.
Sentinel-1: \texttt{COPERNICUS/S1\_GRD} IW, VV, VH and VV$-$VH in dB plus
a mask, ascending and descending orbits pooled, no speckle filtering
beyond the per-period median. PlanetScope: PSScene surface reflectance,
blue, green, red and NIR plus NDVI and a mask, clear pixels from UDM2.
All three are composited into 48 semi-monthly medians over 2022--2023,
with empty periods linearly interpolated. Embeddings: AlphaEarth annual
embeddings for 2022--2024 (192 dimensions), Presto for 2022 and 2023
(256), TESSERA v1.0 for 2024 (128). All model inputs are standardized on
the inner training rows of each fold. Each 10\,km block is assigned to
one of five outer folds by a randomized greedy search that balances fold
size and species support; inner folds are built the same way within each
outer training set. Seeds 42, 43 and 44 change initialization, dropout,
data order and augmentation; folds are identical across seeds.

\section{Quality of the generated labels}
\label{app:qa}

\begin{figure}[H]
  \centering
  \includegraphics{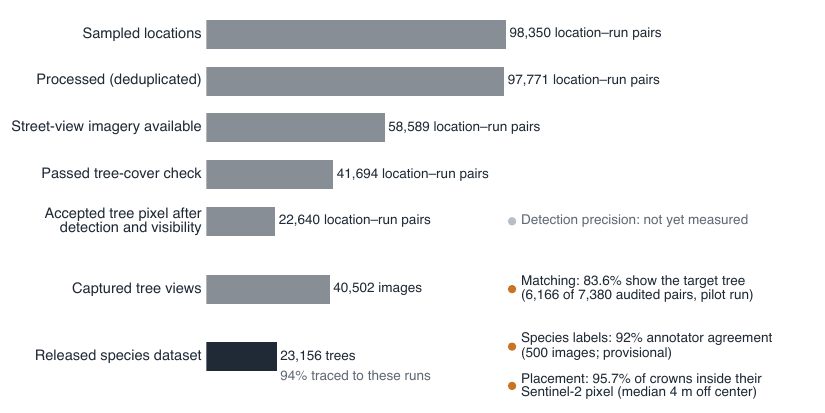}
  \caption{\textbf{NUTMGS collection funnel and quality checks.} Counts at
  each pipeline stage for the 15 production runs that contributed released
  labels: location--run pairs through detection, then images. Units change
  between stages, so no retention rates are shown. Quality checks are
  placed at the stage they audit: matching (83.6\% of 7{,}380 audited image
  pairs from a pilot run show the target tree), species-label agreement
  (92\% on 500 double-annotated images; provisional), and placement (95.7\%
  of crown centroids fall inside their Sentinel-2 pixel). Detection
  precision on candidate trees is not yet measured. 94\% of the 23{,}156
  released trees trace to these runs; the rest come from three Karnataka
  batches whose run logs were not recovered and from 1{,}362 recently
  added labels.}
  \label{fig:funnel}
\end{figure}

\begin{figure}[H]
  \centering
  \includegraphics{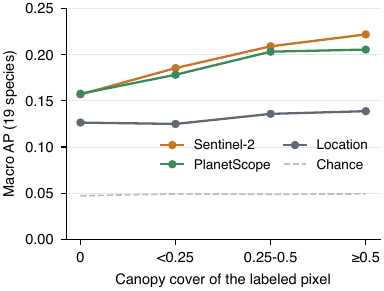}
  \caption{\textbf{Species signal by canopy cover.} Macro AP over 19
  species by canopy cover of the labeled 10\,m pixel (0, $<$0.25,
  0.25--0.5, $\ge$0.5; 10{,}795, 3{,}548, 1{,}762 and 1{,}566 pixels), for
  Sentinel-2 and PlanetScope TempCNN, location only (SINR) and chance, from pooled
  out-of-fold predictions under 10\,km blocked cross-validation.}
  \label{fig:canopy}
\end{figure}

A NUTMGS label is correct only if four conditions hold: the detected crown
is a tree, the street-view image shows that tree, the species label is
right, and the label falls on the satellite pixel that contains the tree.
Figure~\ref{fig:funnel} reports the evidence currently available for each.
Across the 15 production runs that contributed labels, 98{,}350 sampled
locations yielded 58{,}589 with street-view imagery, 41{,}694 that passed
the tree-cover check, 22{,}640 with an accepted tree pixel after detection
and visibility filtering, and 40{,}502 captured tree views. In a manual
audit of 7{,}380 pairs from a pilot run, 83.6\% of street-view
images showed the target tree: 84.3\% for near and 81.4\% for far cameras
(Appendix~\ref{app:matching}). A false detection cannot appear as
the target tree, so this audit already counts detection errors among
retained candidates, and we do not multiply it by detector precision.
Species labels had 92\% inter-annotator agreement on 500
double-annotated images. Agreement bounds label reliability from
above but does not measure accuracy. Finally, 95.7\% of crown centroids fall inside their Sentinel-2 pixel, and
Sentinel-2 macro AP rises
from 0.157 at zero canopy cover to 0.222 at 50\% cover or more, while
location-only AP stays between 0.125 and 0.139, as expected if labels sit
on the pixels that contain their trees (Figure~\ref{fig:canopy}). The 61\% of labeled pixels with
zero mapped canopy suggest that the canopy map misses many farm trees, or
that some labels are displaced by a pixel or more.
\todo{Pending for this subsection: detection precision on the
pipeline's own candidates (farm trees near roads) at its score threshold;
a verified species-label accuracy to replace the provisional 92\%
agreement; and an end-to-end audit of a random sample of final labels
(tree, match, species and pixel checked together).}

\section{Cross-view geolocalization: matching accuracy}
\label{app:matching}

\begin{table}[h]
  \centering\small
  \caption{Cross-view geolocalization matching accuracy on a
  7{,}380-pair human-validated subset.}
  \label{tab:matching}
  \begin{tabular}{lrrrr}
    \toprule
    Category & Correct & Incorrect & Accuracy & Total \\
    \midrule
    All  & 6167 & 1213 & 0.836 & 7380 \\
    Near & 4580 &  851 & 0.843 & 5431 \\
    Far  & 1587 &  362 & 0.814 & 1949 \\
    \bottomrule
  \end{tabular}
\end{table}

\end{document}